\documentclass{article}

\usepackage[main, final]{neurips_2026}

\usepackage[utf8]{inputenc} % allow utf-8 input
\usepackage[T1]{fontenc}    % use 8-bit T1 fonts
\usepackage{hyperref}       % hyperlinks
\usepackage{url}            % simple URL typesetting
\usepackage{booktabs}       % professional-quality tables
\usepackage{amsfonts}       % blackboard math symbols
\usepackage{nicefrac}       % compact symbols for 1/2, etc.
\usepackage{microtype}      % microtypography
\usepackage{xcolor}         % colors
\usepackage{wrapfig}

\usepackage{graphicx}
\usepackage{amsmath}
\usepackage{bbm}
\usepackage{booktabs}
\usepackage{makecell}
\usepackage{amsthm}
\usepackage{amssymb}
\usepackage[table]{xcolor}
\usepackage{soul}            % For text highlighting (\hl)
\usepackage{algorithm}
\usepackage{algpseudocode}
\usepackage{etoc}

\definecolor{tablecell1}{RGB}{242, 242, 242}
\definecolor{tablecell2}{RGB}{205, 232, 248}
\definecolor{tablecell3}{RGB}{255, 242, 204}

\sethlcolor{tablecell2}

\definecolor{softblue}{RGB}{218, 232, 245} % Matches the image's light blue
\sethlcolor{softblue}        % Tell the 'soul' package to use this color for \hl{}
\theoremstyle{plain}
\newtheorem{theorem}{Theorem}[section]
\newtheorem{proposition}[theorem]{Proposition}

\theoremstyle{definition}

\theoremstyle{remark}

\title{GEAR: Bridging the Planner-Actor Gap via Gradient-Aligned Policy Extraction}
\author{%
  \textbf{Yao-Hui Li}$^{1}$ \hspace{1em}
  \textbf{Xin Li}$^{1}$\thanks{Correspondence to: Xin Li <xinli@bit.edu.cn>} \hspace{1em}
  \textbf{Hasnaa Bennis}$^{1}$ \hspace{1em}
  \textbf{Meiju Li}$^{1}$ \\[0.2em]
  \textbf{Boya Zhang}$^{2}$ \hspace{1em}
  \textbf{Yingfang Yuan}$^{3,4}$ \hspace{1em}
  \textbf{Wei Pang}$^{3}$ \\[0.7em]
  {
  $^1$Beijing Institute of Technology, Beijing, China
  } \\[0.1em]
  {
  $^2$Shenzhen Institutes of Advanced Technology, Chinese Academy of Sciences, Shenzhen, China
  } \\[0.1em]
  {
  $^3$Heriot-Watt University, Edinburgh, U.K. \quad
  $^4$Northumbria University, Newcastle upon Tyne, U.K.
  }
}

\begin{document}

\maketitle

\begin{abstract}
Hybrid model-based reinforcement learning (MBRL) integrates lookahead planning with actor-critic optimization for exceptional sample efficiency. However, this decoupled architecture suffers from a critical planner-actor mismatch. Existing policy alignment methods face a structural dilemma: forward KL triggers mode-covering objective conflicts, while reverse KL relies on brittle proxies that bottleneck expressivity. To address this challenge, we propose \underline{\textbf{G}}radient-\underline{\textbf{E}}mbedded \underline{\textbf{A}}lignment \underline{\textbf{R}}egularization (\textbf{GEAR}), a unified in-sample extraction framework. At its core, we derive a first-order geometric alignment metric from the continuous-time Hamilton-Jacobi-Bellman (HJB) equation to evaluate action evolution against the local value gradient. By embedding this metric as an absolute modulation weight, GEAR eliminates spurious imitation and transforms the inherently diffuse forward KL into a focused, mode-seeking objective. Evaluations on the challenging HumanoidBench suite demonstrate GEAR achieves significantly higher sample efficiency and asymptotic performance than state-of-the-art baselines. The project code is available at \href{https://github.com/Arya87/GEAR}{\textcolor{blue}{\nolinkurl{https://github.com/Arya87/GEAR}}}.
\end{abstract}

\section{Introduction}
Model-based reinforcement learning (MBRL) with online planning has demonstrated remarkable data efficiency across various domains, ranging from discrete games \cite{dream, efficientzero, efficientzero_v2}, high-dimensional continuous control \cite{dreamerv2, tdmpc, modem, demo3, slope} and large-scale multi-task settings \cite{dreamerv3, tdmpc2, pwm, newt}. By learning a predictive world model of latent dynamics and rewards, these methods enable internal simulation and lookahead search. This capability significantly enhances sample efficiency compared to purely model-free methods, which must learn policies strictly through trial and error.

However, relying solely on online planning introduces compounding errors and heavy computational burdens in long-horizon tasks. To overcome these limitations, hybrid frameworks that tightly integrate model predictive control (MPC) with model-free actor-critic learning have emerged as a highly effective paradigm \cite{tdmpc, modem, tdmpc2}. By utilizing learned functions to guide and truncate the planning horizon, these methods achieve a critical balance, retaining world-model sample efficiency while ensuring robust asymptotic performance of model-free RL. Despite this success, such hybrid architectures often suffer from an underexplored issue internally: \textbf{\textit{planner-actor mismatch}}. Environment interaction is driven by a model-based planner, whereas the learning process relies on a separate actor-critic to estimate terminal values and construct training targets. This decoupled mechanism, while empirically effective, introduces an inherent discrepancy between the executed planning behavior and the optimized policy.

\begin{figure}[t!]
    \centering
    \includegraphics[width=1.0\linewidth]{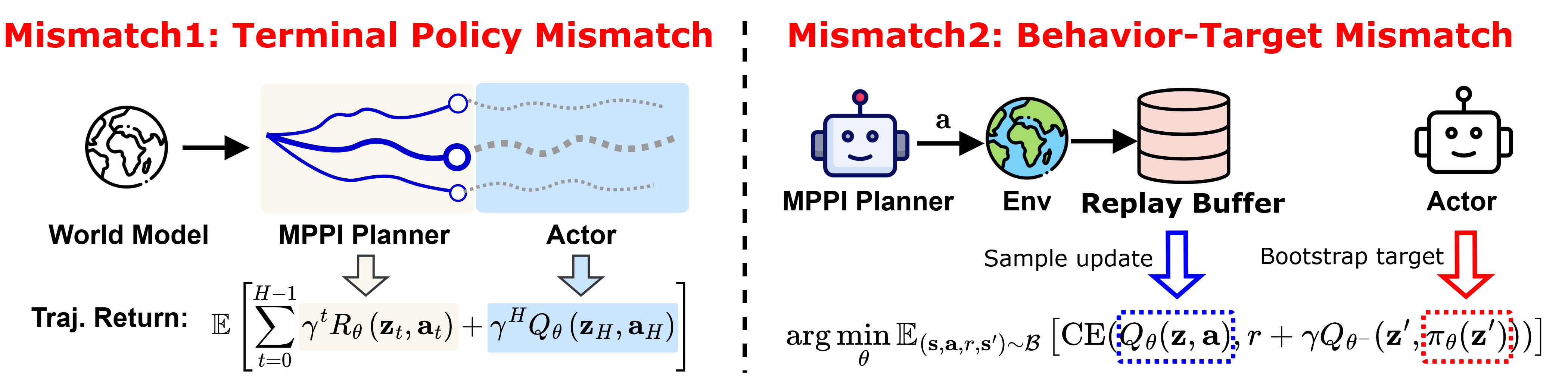}
    \vskip -0.1in
    \caption{\textbf{Illustration of the two-level policy mismatch in MBRL.} \textit{(Left)} Bootstrapping bias: truncating planner trajectories with actor-based value estimates. \textit{(Right)} Behavior-target mismatch: the planner action populates the buffer while the actor constructs TD targets.}
    \label{fig:motivation}
    \vskip -0.1in
\end{figure}

More specifically, as illustrated in Figure~\ref{fig:motivation}, this mismatch arises at two levels. First, during planning, to avoid the expensive computational cost and the accumulation of model errors associated with infinite-horizon rollouts, the prefix of a trajectory is generated by the model-based planner, whereas the terminal value is typically estimated by the critic through the Q-value of the actor's action at the final state. Such a bootstrap implicitly assumes that the planned trajectory will naturally hand over to the actor policy at the horizon boundary. However, in challenging tasks, the actor is often weaker than the planner \cite{bmpc}, leading to biased terminal value estimates. Second, during critic updates, TD targets are commonly constructed using the actor, while the replay data are primarily generated by the planner. As a result, the data distribution is induced by the planner, while the learning signal is partly governed by the actor, creating an inconsistency between policy evaluation and policy improvement.

To mitigate this mismatch, recent works have attempted to explicitly align the actor with the planner. BMPC \cite{bmpc} distills the online Model Predictive Path Integral (MPPI) \cite{mppi} planner via Kullback-Leibler (KL) divergence. While this reduces the planner-actor gap, it requires frequent re-planning to provide up-to-date teacher signals and largely turns actor learning into behavior distillation. As a result, the actor becomes more of an approximate replica of the planner, rather than an improved policy that integrates both behavioral and value information. Other approaches seek to balance behavior imitation with value guidance by augmenting the standard Q-gradient actor loss with planner-guided regularization. BOOM \cite{boom} incorporates a forward KL-style in-sample imitation term on planner-generated data, whereas TD-M(PC)$^2$ \cite{tdmpc_square} adopts a TD3+BC-style \cite{td3_bc} reverse KL regularizer. While these methods successfully avoid frequent online replanning, they present a critical structural dilemma. To evaluate the reverse KL, TD-M(PC)$^2$ requires an analytical density. Since the sample-based, non-parametric planner cannot provide this, the method is forced to rely on an approximate parametric proxy, inherently biasing the extraction. Conversely, BOOM's forward KL offers a clean, likelihood-free alternative, but naively appending it to the standard mode-seeking Q-loss triggers a fundamental objective conflict, resulting in spurious, mode-covering imitation. 

In this paper, we propose \underline{\textbf{G}}radient-\underline{\textbf{E}}mbedded \underline{\textbf{A}}lignment \underline{\textbf{R}}egularization (\textbf{GEAR}), a unified, value-modulated extraction framework that retains the likelihood-free elegance of forward KL while entirely eliminating its objective conflict. Instead of combining disjoint penalties or brittle proxy distributions, our approach builds upon a first-order geometric alignment metric derived from the continuous-time Hamilton-Jacobi-Bellman (HJB) equation. This foundation allows us to rigorously evaluate action evolution against the local value gradient. By embedding this metric as a geometric modulation weight and anchoring it on an absolute gating mechanism rather than relative batch assignments, we eliminate the risk of spurious imitation. This design organically drives the diffuse forward KL objective toward focused, mode-seeking behavior, ensuring stable in-sample policy improvement with strictly aligned guidance.

Empirically, we evaluate our proposed method on HumanoidBench \cite{humanoidbench}, a challenging suite of continuous control tasks featuring highly complex, high-dimensional humanoid robots. Experimental results demonstrate that our gradient-aligned extraction achieves both significantly higher sample efficiency and better asymptotic performance compared to existing SOTA MBRL methods.

\section{Related Work}

\begin{table}[t!]
\centering
\caption{\textbf{Comparison of policy extraction methods in Hybrid MBRLs.} To highlight the core differences in alignment mechanisms, standard actor objectives (e.g., Q-maximization) are omitted. Unlike forward KL methods that suffer from conflicting mode-covering penalties, and reverse KL methods that rely on brittle proxy distributions, GEAR leverages first-order value geometry for value-aware, in-sample policy extraction. }
\label{tab:method_comparison}
\resizebox{\textwidth}{!}{%
\begin{tabular}{l c c c}
\toprule
\textbf{Method} & \textbf{Objective Paradigm} & \textbf{Core Alignment Formulation} & \textbf{Sampling Support} \\
\midrule

% BMPC Row
BMPC \cite{bmpc} & 
\makecell{Online Distillation \\ (Reverse KL)} & 
$\min\limits_{\theta} \mathbb{E}_{\mathbf{z} \sim \mathcal{B}} \Big[ \mathcal{D}_{\text{KL}}\big(\pi_\theta(\cdot|\mathbf{s}) \parallel \hat{\Pi}_{\text{replan}}(\cdot|\mathbf{s})\big) \Big]$ & 
\makecell{Online Planner ($\hat{\Pi}_{\text{replan}}(\cdot|\mathbf{s})$)} \\ 

\midrule

% BOOM Row
BOOM \cite{boom} & 
\makecell{Forward KL} & 
$\max\limits_{\theta} \mathbb{E}_{\mathbf{s}, \textcolor{blue}{\mathbf{a} \sim \mathcal{B}}} \Big[ \exp\big(\frac{Q_\theta(\mathbf{s}, \mathbf{a})}{\tau}\big) \log \pi_\theta(\mathbf{a}|\mathbf{s}) \Big]$ & 
\makecell{Replay Buffer ($\textcolor{blue}{\mathbf{a} \sim \mathcal{B}}$)} \\ 

\midrule

% TD-MPC2 Row
TD-M(PC)$^2$ \cite{tdmpc_square} & 
\makecell{Reverse KL} & 
\makecell{$\max\limits_{\theta} \mathbb{E}_{\mathbf{s} \sim \mathcal{B}, \textcolor{red}{\mathbf{a} \sim \pi_\theta(\cdot|\mathbf{s})}} \big[ Q_\theta(\mathbf{s}, \mathbf{a}) \big]$ \\ s.t. $\mathcal{D}_{\text{KL}}\big(\pi_\theta(\cdot|\mathbf{s}) \parallel \hat{\Pi}_{\text{elite}}(\cdot|\mathbf{s})\big) \le \epsilon$} & 
\makecell{Actor Policy ($\textcolor{red}{\mathbf{a} \sim \pi_\theta}$)} \\

\midrule

% MRSQ Row
MRS.Q \cite{mrsq} & 
\makecell{Massive Q-Ensemble} & 
\makecell{$\max\limits_{\theta} \mathbb{E}_{\mathbf{s} \sim \mathcal{B}, \textcolor{red}{\mathbf{a} \sim \pi_\theta(\cdot|\mathbf{s})}} \Big[ \min\limits_{i=1..10} Q_i(\mathbf{s}, \mathbf{a}) \Big]$} & 
\makecell{Actor Policy ($\textcolor{red}{\mathbf{a} \sim \pi_\theta}$)} \\ 

\midrule

% Ours Row
\textbf{GEAR(Ours)} & 
\makecell{\textbf{Gradient-Aligned} \\ \textbf{In-Sample Extraction}} & 
\makecell{$\max\limits_{\theta} \mathbb{E}_{\mathbf{s}, \textcolor{blue}{\mathbf{a} \sim \mathcal{B}}} \Bigg[ \bigg[ \underbrace{A^{(0)}}_{\text{0-order}} + \underbrace{\lambda \mathbbm{1}_{A^{(0)}>0} A^{(1)}}_{\text{1st-order}} \bigg]_+^2 \log \pi_\theta(\mathbf{a}|\mathbf{s}) \Bigg]$} & 
\makecell{\textbf{Replay Buffer} ($\textcolor{blue}{\mathbf{a} \sim \mathcal{B}}$)} \\ 

\bottomrule
\end{tabular}%
}
\vskip -0.15in
\end{table}

\paragraph{Planning-driven MBRL.}
Planning-driven MBRL scales to high-dimensional control by tightly coupling lookahead search with parametric policy learning \cite{STEVE, MBPO, POPLIN}. While methods vary in their coupling mechanisms, ranging from policy-constrained sampling \cite{loop} to joint latent dynamics learning \cite{tdmpc, tdmpc2}, they position the actor as an informed prior to accelerate planning. However, this structural integration inevitably induces planner-actor mismatch, a fundamental behavioral mismatch between the non-parametric planner and the parametric actor. To suppress the resulting OOD overestimation, MRS.Q \cite{mrsq} penalizes mismatched actions using a massive pessimistic Q-ensemble. Alternatively, alignment-based methods tackle the mismatch directly: BMPC \cite{bmpc} purely imitates the planner by discarding explicit policy optimization, whereas TD-M(PC)$^2$ \cite{tdmpc_square} enforces a reverse KL constraint against a Gaussian proxy fitted to elite samples. Most related to our work, BOOM \cite{boom} employs a Q-weighted forward KL alignment to preserve distributional consistency without relying on brittle proxies. However, BOOM naively appends this likelihood-free imitation as an additive penalty. This structural disconnect triggers objective conflict with the standard mode-seeking Q-loss, leaving the inherent mode-covering pathology of forward KL unresolved. In contrast, our approach structurally resolves this conflict by embedding the critic's gradient as a modulation weight, enabling focused mode-seeking extraction. Detailed comparison is summarized in Table~\ref{tab:method_comparison}.

\paragraph{Offline Policy Extraction.}
Although planning-driven MBRL operates online, optimizing the actor from the planner's buffer poses a fundamental offline extraction challenge: evaluating the Q-function on the actor's generated, unseen actions triggers OOD overestimation. To constrain these updates safely, it is natural to adopt explicit policy regularization of offline RL \cite{td3_bc, BEAR}, importance sampling \cite{awac} and in-sample learning \cite{iql, cql}. Implicit Value Regularization (IVR) \cite{IVR} introduces a behavior penalty into the reward, modifying the Bellman operator to evaluate only dataset actions and strictly avoid extrapolation errors. Although IVR ensures in-sample safety here, it relies entirely on zero-order evaluations, ignoring local gradient geometry. To inject directional guidance, UniRL \cite{unirl} extends IVR by matching the in-sample gradient with the standard policy gradient. However, this requires a complex auxiliary neural network to minimize gradient distances, destabilizing training. In contrast, our approach directly embeds the critic's first-order gradient as a simple modulation weight, achieving focused extraction and strict in-sample safety without relying on any auxiliary networks.

\section{Preliminaries}

\subsection{Problem Formulation}
We consider the problem formulated as an infinite-horizon Markov Decision Process (MDP), characterized by the tuple $\mathcal{M}=\langle\mathcal{S},\mathcal{A},r,\mathcal{P},\gamma\rangle$. Here, $\mathcal{S}$ and $\mathcal{A}$ denote the state space and action space, respectively. The environment dynamics are governed by the transition probability $\mathcal{P}(\mathbf{s}_{t+1}|\mathbf{s}_t,\mathbf{a}_t)$, while the agent receives a feedback signal defined by the reward function $r(\mathbf{s}_t, \mathbf{a}_t) \in \mathbb{R}$. $\gamma\in[0,1)$ serves as the discount factor balancing immediate and future returns. Starting from an initial state $\mathbf{s}_0\in\mathcal{S}$, the fundamental objective of an RL agent is to learn a policy $\pi_\theta(\cdot|\mathbf{s}_t)$, parameterized by $\theta$, to maximize the expected discounted return. The optimal policy $\pi^*$ is therefore defined as $\pi^*=\arg\max_\pi\mathbb{E}_{\mathbf{a}_t\sim\pi(\cdot|\mathbf{s}_t),\mathbf{s}_t\sim\mathcal{P}}\left[\sum_{t=1}^T\gamma^tr(\mathbf{s}_t,\mathbf{a}_t)\right]$.

\subsection{Model-based Planning}
We build our method upon \textbf{TD-MPC2} \cite{tdmpc2}, a scalable plan-based MBRL framework. While TD-MPC2 is capable of large-scale multi-task learning, we omit the task embedding formulation and focus on its single-task setting for clarity. The algorithm learns a latent-space world model parameterized by $\theta$, comprising five core components: an encoder $\mathbf{z} = h_{\theta}(\mathbf{s})$ mapping environment states to latent representations; a latent dynamics model $\mathbf{z}' = d_{\theta}(\mathbf{z}, \mathbf{a})$ predicting future latent states; a reward predictor $\hat{r} = R_{\theta}(\mathbf{z}, \mathbf{a})$; a Q-value estimator $\hat{q} = Q_{\theta}(\mathbf{z}, \mathbf{a})$; and a prior policy network $\mathbf{a} \sim \pi_{\theta}(\mathbf{z})$. Similar to standard actor-critic approaches, TD-MPC2 learns the Q-function through iterative Bellman updates, while the policy network is optimized to maximize the expected Q-value alongside an entropy regularization term. For notational simplicity, $\theta$ collectively  denotes all trainable network parameters. 

During environment interaction, TD-MPC2 derives its behavior via MPPI control. Specifically, the planner iteratively samples action sequences over a horizon $H$ from a parameterized Gaussian distribution $\mathcal{N}(\mu, \sigma^2)$. The distribution parameters are updated using the top-$k$ trajectories to maximize the expected cumulative return:
\begin{equation}
\mu^*, \sigma^* = \arg\max_{(\mu, \sigma)} \mathbb{E}_{\mathbf{a}_{t:t+H-1} \sim \mathcal{N}(\mu, \sigma^2)} \left[ J(\tau) \right], 
\end{equation}
where the trajectory objective $J(\tau)$ evaluates both the simulated intermediate rewards and the terminal state value:
\begin{equation}
J(\tau) = \sum_{h=0}^{H-1} \gamma^h R_\theta(\mathbf{z}_{t+h}, \mathbf{a}_{t+h}) + \gamma^H Q_\theta(\mathbf{z}_{t+H}, \mathbf{a}_{t+H}).
\end{equation}
By incorporating the learned Q-value function to bootstrap the terminal state, TD-MPC2 effectively truncates the planning horizon, blending the long-term foresight of model-free RL with the sample efficiency of model-based planning.

\section{Method}

\subsection{Revisiting Policy Extraction: Forward vs. Reverse KL}
\label{sec:revisit_kl}
To address the \textit{planner-actor mismatch} in hybrid MBRL, we can directly imitate the actions stored in the replay buffer $\mathcal{B}$, inherently generated by the planner $\Pi$, to align behaviors without impairing training efficiency. Moving beyond pure behavioral cloning (e.g., BMPC \cite{bmpc}), recent works seek to balance imitation learning with value guidance by augmenting the standard Q-gradient actor loss with planner-guided regularization. Typically, this extraction is formulated as minimizing either the forward KL \cite{boom} or reverse KL \cite{tdmpc_square} divergence.

\textbf{(1) Forward KL:} $\mathcal{D}_{\text{KL}}(\Pi \parallel \pi_\theta)$

Since the exact action likelihood of the sample-based MPPI planner $\Pi$ is intractable, prior works like BOOM \cite{boom} employ a likelihood-free alignment metric. By discarding the intractable planner entropy, the forward KL simplifies into a weighted behavior cloning objective over the replay buffer data $\mathcal{B}$. BOOM integrates this alignment term into the standard maximum-entropy actor objective:
\begin{equation}
    \max_{\theta} \underbrace{\mathcal{J}_{\text{SAC}}(\theta)}_{\text{mode-seeking Q-loss}} + \underbrace{\lambda \mathcal{J}_{\text{F-KL}}(\theta)}_{\text{mode-covering imitation}}
\end{equation}
where $\mathcal{J}_{\text{SAC}}(\theta) = \mathbb{E}_{\mathbf{s} \sim \mathcal{B}} \Big[ \mathbb{E}_{\mathbf{a}_\pi \sim \pi_\theta(\cdot|\mathbf{z})} \big[ Q_\theta(\mathbf{z}, \mathbf{a}_\pi) \big] + \alpha \mathcal{H}\big(\pi_\theta(\cdot|\mathbf{z})\big) \Big], \mathbf{z} = h_{\theta}(\mathbf{s})$, represents the mode-seeking RL objective with entropy $\mathcal{H}$, and the likelihood-free imitation term is defined as:
\begin{equation}
    \mathcal{J}_{\text{F-KL}}(\theta) = \mathbb{E}_{\mathbf{s}, \textcolor{blue}{\mathbf{a} \sim \mathcal{B}}} \left[ w(\mathbf{z}, \mathbf{a}) \log \pi_\theta(\mathbf{a}|\mathbf{z}) \right], z=h_\theta(s), \quad \text{with} \quad w(\mathbf{z}, \mathbf{a}) \propto \exp \big( Q_\theta(\mathbf{z}, \mathbf{a}) / \tau \big).
\end{equation}
While this likelihood-free formulation is elegant, it suffers from two critical limitations. First, the inherently \textit{mode-covering} forward KL penalty strictly conflicts with the \textit{mode-seeking} Q-gradient loss. This forces the unimodal actor to allocate probability mass across multiple conflicting modes, limiting the precision of the extracted policy. Second, the exponential weighting mechanism evaluates actions strictly relative to the sampled batch. If a batch consists entirely of sub-optimal actions, the relatively highest-valued action still receives a dominant effective weight. This relative assignment causes severe weight explosion and spurious imitation of low-quality targets.

\textbf{(2) Reverse KL:} $\mathcal{D}_{\text{KL}}(\pi_\theta \parallel \Pi)$

To enable the use of the reverse KL divergence, methods like TD-M(PC)$^2$ \cite{tdmpc_square} must explicitly construct a tractable proxy for the non-parametric planner. Specifically, they approximate the planner using a parametric surrogate distribution $\hat{\Pi}_{\text{elite}}(\cdot|\mathbf{z})$, fitted using the top-$k$ elite samples obtained from the MPPI iterations. The actor is then optimized to maximize the expected Q-value, subject to a behavioral constraint against this proxy planner:
\begin{equation}
    \max_{\theta} \mathbb{E}_{\mathbf{s} \sim \mathcal{B}, \textcolor{red}{\mathbf{a} \sim \pi_\theta(\cdot|\mathbf{z})}} \big[ Q_\theta(\mathbf{z}, \mathbf{a}) \big], \mathbf{z} = h_{\theta}(\mathbf{s}) \quad \text{s.t.} \quad \mathcal{D}_{\text{KL}}\big(\pi_\theta(\cdot|\mathbf{z}) \parallel \hat{\Pi}_{\text{elite}}(\cdot|\mathbf{z})\big) \le \epsilon.
\end{equation}
Unlike forward KL, this objective is natively \textit{mode-seeking}, encouraging the actor to actively locate the peak using the critic's local gradients. However, compressing complex elite samples into a simple Gaussian discards crucial behavioral information. More critically, the high concentration of elite samples frequently causes severe variance collapse in the proxy distribution. This creates an artificially rigid KL boundary that prematurely penalizes exploration and severely destabilizes training via exploding gradients.

This establishes a critical dilemma: Forward KL offers a clean likelihood-free implementation but suffers from objective conflicts and spurious imitation, whereas Reverse KL provides cohesive mode-seeking guidance but relies on brittle proxy distributions. This naturally raises the question: \textit{Can we retain the likelihood-free elegance of forward KL, while replacing the conflicting multi-objective combination with a \textbf{unified, value-modulated} extraction? Furthermore, by anchoring this modulation on an absolute gating mechanism rather than relative batch assignments, can we eliminate spurious imitation and drive a diffuse objective toward focused, mode-seeking behavior?}

\subsection{Theoretical Motivation from Continuous-Time HJB}
\label{sec:hjb_motivation}
To achieve unified, value-modulated extraction, we seek a geometric signal that complements zero-order value comparisons. Standard value-weighted forward KL methods use scalar action values without explicitly evaluating whether the displacement toward a candidate agrees with the critic's local ascent direction. Moreover, adding an imitation penalty to a Q-maximization objective can produce competing actor updates. This motivates incorporating directional information directly into the extraction weights. We draw inspiration from continuous-time optimal control through the Hamilton--Jacobi--Bellman (HJB) equation.

For theoretical clarity, we formulate the following analysis in the original Markov state space, denoted by $\mathbf{s}$. For a deterministic continuous-time system governed by
$\dot{\mathbf{s}}(t)=f(\mathbf{s}(t),\mathbf{a}(t))$, applying the dynamic programming principle and a first-order Taylor approximation yields the Hamilton--Jacobi--Bellman (HJB) equation for the continuous $Q$-function \cite{hjb}:
\begin{equation}
    \gamma Q^{\text{HJB}}(\mathbf{s},\mathbf{a})
    =
    \max_{\mathbf{a}\in\mathcal{A}}
    \left[
    r(\mathbf{s},\mathbf{a})
    +
    \nabla_{\mathbf{s}}Q^{\text{HJB}}(\mathbf{s},\mathbf{a})
    \cdot f(\mathbf{s},\mathbf{a})
    +
    \nabla_{\mathbf{a}}Q^{\text{HJB}}(\mathbf{s},\mathbf{a})
    \cdot\dot{\mathbf{a}}
    \right].
\end{equation}
The right-hand side of this equation explicitly reveals that the instantaneous value improvement is governed by the joint dynamics of two factors: the environmental state transitions $\nabla_{\mathbf{s}}Q\cdot f(\mathbf{s},\mathbf{a})$ and the action evolution $\nabla_{\mathbf{a}}Q\cdot\dot{\mathbf{a}}$. Directional alignment leads to more efficient improvement.

Inspired by the HJB equation insight that optimal value improvement requires aligning action evolution with the local gradient, we frame the policy update evaluation as a fundamental question: \textit{given a fixed state $\mathbf{s}$, how does shifting a base behavior $\mathbf{a}_{\text{base}}$ toward a target action $\mathbf{a}_{\text{target}}$ alter the Q-value?} Since this evaluation occurs at a stationary state, the virtual state displacement is zero ($\dot{\mathbf{s}} = \mathbf{0}$), eliminating the state-transition term from the HJB expansion. The instantaneous value improvement is thus dictated by the action evolution. By parameterizing this action evolution as the displacement $\dot{\mathbf{a}} \approx \mathbf{a}_{\text{target}} - \mathbf{a}_{\text{base}}$, we derive a general first-order geometric alignment metric:
\begin{equation}
    A_{\text{align}}(\mathbf{s}, \mathbf{a}_{\text{target}}) = \left\langle \mathbf{a}_{\text{target}} - \mathbf{a}_{\text{base}}, \nabla_{\mathbf{a}_{\text{target}}} Q(\mathbf{s}, \mathbf{a}_{\text{target}}) \right\rangle.
    \label{eq:hjb_alignment}
\end{equation}
% Crucially, this alignment metric provides the exact mathematical mechanism required to achieve the proposed structural fusion. Rather than naively appending a mode-covering forward KL penalty to a mode-seeking Q-loss, a combination that fundamentally triggers objective conflict, we directly embed the first-order Q-gradient information into the likelihood-free extraction process. By modulating the KL objective with this geometric filter, the extraction selectively promotes targets that align with the critic's local steepest ascent and penalizes conflicting ones. This structural integration breaks the symmetry among competing modes and eliminates the underlying objective mismatch. Consequently, the inherently diffuse forward KL is transformed into a focused, mode-seeking objective that operates in complete synergy with the standard value optimization.

Crucially, this alignment metric provides a mechanism for the proposed structural fusion. Rather than appending a mode-covering forward KL penalty to a mode-seeking Q-loss, which can produce conflicting actor updates, we embed first-order Q-gradient information directly into the likelihood-free extraction process. The resulting geometric weighting favors targets aligned with the critic's local steepest ascent and suppresses conflicting ones. This encourages selective extraction among competing modes, integrating imitation and value guidance into a unified objective with focused, mode-seeking behavior. In our latent MBRL implementation, $\mathbf{s}$ is encoded as $\mathbf{z}=h_\theta(\mathbf{s})$, and the action-space alignment metric in Eq.~\ref{eq:hjb_alignment} is instantiated using the latent critic.

\subsection{Gradient-Aligned In-Sample Policy Extraction}

Motivated by the HJB analysis in Section~\ref{sec:hjb_motivation}, we propose \textbf{Gradient-Embedded Alignment Regularization}. By fusing a zero-order global advantage with a first-order gradient alignment, we modulate the imitation weights to achieve mode-seeking behavior within a stable, likelihood-free objective.

\paragraph{Zeroth-order Global Advantage.} 
We first construct a zero-order advantage to measure the relative value of a planner action $\mathbf{a}$ compared to the current actor action $\mathbf{a}_\pi \sim \pi_\theta(\cdot|\mathbf{z})$:
\begin{equation}
    A^{(0)}(\mathbf{z}, \mathbf{a}) = \frac{Q_\theta(\mathbf{z}, \mathbf{a}) - Q_\theta(\mathbf{z}, \mathbf{a}_\pi)}{\alpha}, \quad \text{with } \mathbf{a}_\pi \sim \pi_\theta(\cdot|\mathbf{z}),
    \label{eq:zero_adv}
\end{equation}
where $\alpha$ is a scaling temperature. This isolates actions that are globally preferable but remains inherently blind to the local gradient of the value landscape.

\paragraph{First-order Gradient Alignment.} 
To incorporate the directional guidance derived in Eq.~\ref{eq:hjb_alignment}, we instantiate the theoretical alignment metric $A_{\text{align}}$ by setting the base behavior to the actor's current mean ($\mathbf{a}_{\text{base}} = \boldsymbol{\mu}_\theta(\mathbf{z})$) and the target to the planner action ($\mathbf{a}_{\text{target}} = \mathbf{a}$). This yields the first-order advantage:
\begin{equation}
    A^{(1)}(\mathbf{z}, \mathbf{a}) = \left\langle \mathbf{a} - \boldsymbol{\mu}_\theta(\mathbf{z}), \nabla_{\mathbf{a}} Q_\theta(\mathbf{z}, \mathbf{a}) \right\rangle.
    \label{eq:first_adv}
\end{equation}
A positive $A^{(1)}$ explicitly confirms that pulling the actor toward $\mathbf{a}$ is locally consistent with the critic's direction of steepest ascent. By enforcing this directional consistency, we guarantee that the imitation update inherently drives value improvement, effectively filtering out geometrically conflicting targets that would otherwise pull the policy in divergent directions.

\paragraph{Advantage Modulation and Weighting.}
We combine these two scales of evaluation to form a modulated advantage:
\begin{equation}
    A(\mathbf{z}, \mathbf{a}) = A^{(0)}(\mathbf{z}, \mathbf{a}) + \lambda \cdot \mathbbm{1}_{A^{(0)}(\mathbf{z}, \mathbf{a}) > 0} \cdot A^{(1)}(\mathbf{z}, \mathbf{a}),
    \label{eq:final_adv}
\end{equation}
where $\lambda$ controls the alignment strength. The indicator function ensures that the geometric filter only refines already-promising samples, preventing sub-optimal actions from being promoted merely due to locally favorable slopes. To ensure training stability, we map this advantage to a bounded imitation weight via a truncated polynomial form:
\begin{equation}
    w_{\text{align}}(\mathbf{z}, \mathbf{a}) = \left[ \mathrm{clip} \left( 1 + \frac{A(\mathbf{z}, \mathbf{a})}{2}, 0, w_{\max} \right) \right]^2,
    \label{eq:final_weight}
\end{equation}
where $w_{\max}$ is the clipping upper bound. This formulation keeps the imitation weight bounded to prevent unstable gradients caused by outlier advantages, while assigning zero weight to samples with sufficiently negative modulated advantages. 

\paragraph{Unified Value-Modulated Extraction Objective.}
Crucially, we utilize the critic's local geometry strictly for value modulation, refraining from perturbing the underlying buffer actions. Instead, the actor is optimized by maximizing the gradient-aligned weighted likelihood. By structurally fusing the value modulation into the extraction process, we replace the conflicting multi-objective combination with a single, unified policy extraction target:
\begin{equation}
    \mathcal{J}_{\text{align}}(\theta) = \mathbb{E}_{\mathbf{s}, \textcolor{blue}{\mathbf{a} \sim \mathcal{B}}} \Big[ w_{\text{align}}(\mathbf{z}, \mathbf{a}) \log \pi_\theta(\mathbf{a}|\mathbf{z}) \Big] + \alpha \mathcal{H}\big(\pi_\theta(\cdot|\mathbf{z})\big), \quad \mathbf{z} = h_{\theta}(\mathbf{s})
\label{eq:extraction_objective}
\end{equation}
where $\mathcal{H}$ provides the regularization of entropy. This objective resolves the dilemma outlined in Section~\ref{sec:revisit_kl}: it retains the likelihood-free simplicity of forward KL extraction while equipping it with the cohesive, mode-seeking properties previously exclusive to reverse KL methods.

\subsection{Theoretical Analysis}
% In this section, we theoretically justify our gradient-aligned in-sample policy extraction. We first establish that in-sample learning safely bounds the performance gap and prevents OOD overestimation. We then prove that our truncated weighting scheme breaks mode-covering via support sparsity, and finally demonstrate that first-order alignment guarantees monotonic local value ascent.

Unlike BMPC \cite{bmpc} requiring active online replanning, our objective extracts the actor $\pi_\theta$ directly using the \textit{historical planner policy} $\Pi$ stored in the replay buffer $\mathcal{B}$. While our action sampling is strictly based on $\Pi$, the imitation weights $w_{\text{align}}$ effectively reshape the fitting target. Mathematically, our weighted objective implicitly defines a refined target distribution $\tilde{\Pi}$:
\begin{equation}
    \tilde{\Pi}(\mathbf{a}|\mathbf{z}) \propto w_{\text{align}}(\mathbf{z}, \mathbf{a}) \Pi(\mathbf{a}|\mathbf{z}).
\end{equation}
Minimizing the forward KL divergence to this target, $\mathcal{D}_{\mathrm{KL}}(\tilde{\Pi} \parallel \pi_\theta)$, requires maximizing the expected log-likelihood $\mathbb{E}_{\mathbf{a} \sim \tilde{\Pi}} [\log \pi_\theta(\mathbf{a}|\mathbf{z})]$. Since the implicit normalization constant of $\tilde{\Pi}$ is independent of the actor parameters $\theta$, this optimization is mathematically equivalent to maximizing our tractable, unnormalized weighted likelihood objective:
\begin{equation}
    \arg\min_\theta \mathcal{D}_{\mathrm{KL}}(\tilde{\Pi} \parallel \pi_\theta) \equiv \arg\max_\theta \mathbb{E}_{\mathbf{a} \sim \Pi} \big[ w_{\text{align}}(\mathbf{z}, \mathbf{a}) \log \pi_\theta(\mathbf{a}|\mathbf{z}) \big].
\end{equation}
\begin{proof}[Derivation]
See Appendix~\ref{appendix:objective_derivation} for the full derivation.
\end{proof}

\paragraph{Safety of In-Sample Learning.} 
Because the refined target distribution $\tilde{\Pi}$ is constructed strictly within the support of the buffer $\mathcal{B}$, our method structurally satisfies the in-sample safety condition. By ensuring that the learned policy aligns with this safe target, we inherit robust theoretical guarantees against out-of-distribution errors. Adapting the theoretical framework from \cite{boom} to our refined target $\tilde{\Pi}$, we can establish strict bounds on both the performance degradation and value overestimation:
\begin{theorem}[In-Sample Safety Bounds, adapted from \cite{boom}]
\label{thm:safety_bounds}
Let $\tilde{\Pi}$ be the refined empirical distribution constrained within the replay buffer $\mathcal{B}$, and $\pi_\theta$ be the learned actor policy. Assume the per-step reward is bounded by $R_{\max}$, the discount factor is $\gamma \in [0, 1)$, and $Q(\mathbf{z}, \mathbf{a})$ is $L_Q$-Lipschitz continuous in $\mathbf{a}$. If the extraction objective ensures $\mathcal{D}_{\mathrm{KL}}(\tilde{\Pi} \parallel \pi_\theta) \le \varepsilon$ for any state $\mathbf{z}$, then both the return gap and the Q-value expected error are strictly bounded:
\begin{equation}
    |J(\tilde{\Pi}) - J(\pi_\theta)| \le \frac{R_{\max}}{1-\gamma}\sqrt{2\epsilon}, \quad \text{and} \quad
    |Q(\mathbf{z}, \mathbf{a}_{\tilde{\Pi}}) - Q(\mathbf{z}, \mathbf{a}_\pi)| \le L_Q \cdot D(\varepsilon),
\end{equation}
where $D(\varepsilon)$ is a deterministic upper bound on the action divergence strictly dependent on $\varepsilon$.
\end{theorem}
\begin{proof}
    The formal proof refers to \cite{boom}, which is applied here to our refined target distribution $\tilde{\Pi}$.
\end{proof}
% Theorem \ref{thm:safety_bounds} theoretically justifies the robustness of our framework. Because our extraction objective (Eq.~\ref{eq:extraction_objective}) strictly aligns the actor with the in-sample distribution $\tilde{\Pi}$ rather than querying the critic with OOD generated actions $\mathbf{a}_\pi \sim \pi_\theta$, it bounds the Q-value gap. This ensures stable policy improvement and eradicates the severe overestimation issues that plague unconstrained reverse KL methods.

\paragraph{Breaking Mode-Covering via Support Sparsity.}
While safe, standard in-sample extraction methods (e.g., BOOM \cite{boom}) intrinsically suffer from mode-covering behavior. We formally demonstrate that our truncated weighting method mathematically breaks this limitation by strategically shrinking the support set of the target distribution, defined as $\mathrm{supp}(P(\cdot|\mathbf{z})) = \{\mathbf{a} \in \mathcal{A} \mid P(\mathbf{a}|\mathbf{z}) > 0\}$.
\begin{proposition}[Support Sparsity Breaks Mode-Covering]
\label{prop:support_sparsity}
Let $\Pi(\mathbf{a}|\mathbf{z})$ be the empirical planner distribution. Under standard exponential weighting, the refined target $\tilde{\Pi}_{\text{exp}}$ strictly preserves the planner's support: $\mathrm{supp}(\tilde{\Pi}_{\text{exp}}) = \mathrm{supp}(\Pi)$. Conversely, our truncated weighting $w_{\text{align}}$ explicitly zeroes out suboptimal regions, inducing a strictly sparser support set for our target $\tilde{\Pi}_{\text{ours}}$:
\begin{equation}
    \mathrm{supp}(\tilde{\Pi}_{\text{ours}}) = \mathrm{supp}(\Pi) \setminus \mathcal{A}_{\text{subopt}}(\mathbf{z}),
\end{equation}
where $\mathcal{A}_{\text{subopt}}(\mathbf{z}) = \{\mathbf{a} \in \mathrm{supp}(\Pi) \mid A(\mathbf{z}, \mathbf{a}) \le -2\}$ denotes the eliminated suboptimal actions.
\end{proposition}
\begin{proof}
    See Appendix~\ref{appendix:proof_support_sparsity} for detailed proof.
\end{proof}

\paragraph{Monotonic Local Ascent via First-Order Alignment.}
Beyond breaking mode-covering, our framework structurally guarantees a steeper local ascent. While standard in-sample methods rely solely on zero-order scalars ($A^{(0)}$) and remain blind to value geometry, we formally prove that injecting our first-order alignment, $A^{(1)}(\mathbf{z}, \mathbf{a}) = \left\langle \mathbf{a} - \boldsymbol{\mu}_\theta(\mathbf{z}), \nabla_{\mathbf{a}} Q_\theta(\mathbf{z}, \mathbf{a}) \right\rangle$, geometrically coerces the actor's update direction to align with the critic's steepest ascent. Assuming the value landscape is locally smooth in the vicinity of the policy mean, we formally demonstrate that:
\begin{theorem}[Gradient Alignment Guarantees Superior Local Ascent]
\label{thm:gradient_ascent}
Let $\mu_\theta(\mathbf{z})$ be the mean of a Gaussian actor policy, and $\mathbf{d}_Q = \nabla_{\mathbf{a}} Q_\theta(\mathbf{z}, \mathbf{a}) |_{\mathbf{a}=\mu_\theta}$ be the local steepest ascent direction of the critic. Let $\Delta \mu_{\text{zero}}$ denote the expected policy update driven by a purely zero-order baseline advantage $A^{(0)}$, and $\Delta \mu_{\text{align}}$ denote the update driven by our geometrically modulated advantage $A = A^{(0)} + \lambda \cdot \mathbbm{1}_{A^{(0)}(\mathbf{z}, \mathbf{a}) > 0} \cdot A^{(1)}$. The projection of our aligned policy update onto the true value gradient is strictly greater than or equal to the unaligned baseline:
\begin{equation}
    \mathbf{d}_Q^\top \Delta \mu_{\text{align}} \ge \mathbf{d}_Q^\top \Delta \mu_{\text{zero}}.
\end{equation}
\end{theorem}
\begin{proof}
    See Appendix~\ref{appendix:proof_gradient_ascent} for detailed proof.
\end{proof}

\begin{figure}[t!]
    \centering
    \includegraphics[width=1.0\linewidth]{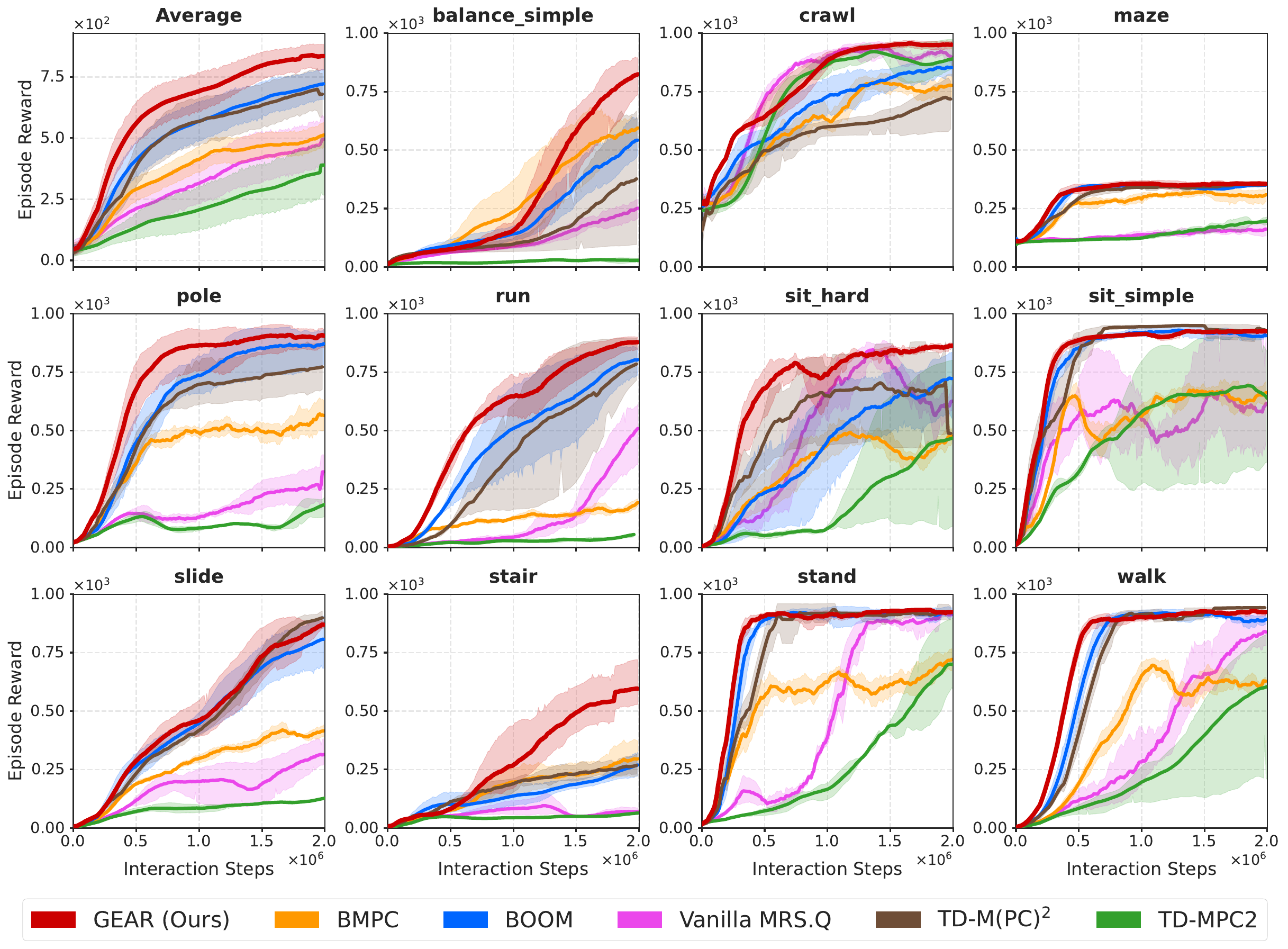}
    \caption{\textbf{Overall performance of HumanoidBench.}  Top-left: aggregate average return. Curves and shaded regions represent the mean and 95\% CIs over 5 seeds (3 seeds for TD-MPC2).}
    \label{fig:humanoid_bench}
    \vskip -0.1in
\end{figure}

\section{Experiments}

\subsection{Experimental Setup}
\paragraph{Baselines.}We compare GEAR against representative online RL algorithms, with a specific focus on planning-driven MBRL and recent policy extraction algorithms: (1) \textbf{TD-MPC2} \cite{tdmpc2}: a foundational planning-driven MBRL algorithm that relies on an MPPI planner without explicit actor-planner alignment; (2) \textbf{BMPC} \cite{bmpc}: an actor-aligned variant of TD-MPC2 that distills the online MPPI planner via behavioral cloning, which heavily relies on frequent online re-planning; (3) \textbf{BOOM} \cite{boom}: an extraction method that incorporates a likelihood-free forward KL penalty for in-sample imitation, representing inherently mode-covering extraction; (4) \textbf{TD-M(PC)$^2$} \cite{tdmpc_square}: an approach adopting a reverse KL regularizer, which forces reliance on an approximate parametric proxy since the sample-based, non-parametric planner cannot provide an exact analytical density; (5) \textbf{Vanilla MRS.Q} \cite{mrsq}: for a fair comparison, we reimplement its core mechanism within the TD-MPC2 architecture, suppressing overestimation via aggressive minimization across a massive Q-ensemble.

\paragraph{Benchmark.}We evaluate our method on a challenging suite of 11 high-dimensional locomotion tasks from \texttt{HumanoidBench} \cite{humanoidbench}. These tasks feature a simulated Unitree H1hand humanoid robot with a 61-dimensional continuous action space. Unlike standard continuous control environments, controlling this high-dimensional humanoid requires the algorithm to carefully manage whole-body balance and complex physical dynamics. Empirical evaluations on this benchmark indicate that standard end-to-end RL algorithms (e.g., SAC \cite{sac}, DreamerV3 \cite{dreamerv3}, and TD-MPC2 \cite{tdmpc2}) struggle with controlling the complex humanoid robot dynamics and solving the most challenging tasks.

\paragraph{Implementation Details.} See Appendix~\ref{sec:imple_details} for full implementation details. Notably, GEAR inherits BOOM's default hyperparameters and requires no task-specific tuning across any environment.

\begin{table}[t!]
\centering
\caption{\textbf{Final performance of different algorithms.} Scores are averaged over the final 10\% training steps over 5 seeds. The best score is highlighted in \hl{\textbf{colorbox}}, and the second best is \underline{underlined}.}
\label{tab:final_performance}
\resizebox{\textwidth}{!}{%
\begin{tabular}{lllllll}
\toprule
\textbf{Task} & \textbf{TD-MPC2} & \textbf{BMPC} & \textbf{BOOM} & \textbf{Vanilla MRS.Q} & \textbf{TD-M(PC)$^2$} & \textbf{GEAR (Ours)} \\
\midrule
\texttt{balance\_simple} & $28.45 \pm 8.27$ & $\underline{594.70} \pm 129.84$ & $542.35 \pm 121.85$ & $251.38 \pm 79.77$ & $381.65 \pm 264.74$ & $\hl{\textbf{824.45}} \pm 82.34$ \\
\texttt{crawl}           & $890.05 \pm 60.39$ & $777.05 \pm 87.10$ & $853.01 \pm 76.64$ & $\underline{890.63} \pm 158.56$ & $709.08 \pm 147.16$ & $\hl{\textbf{951.00}} \pm 31.29$ \\
\texttt{maze}            & $197.01 \pm 34.89$ & $309.08 \pm 63.29$ & $\underline{350.54} \pm 6.98$ & $162.14 \pm 66.94$ & $350.09 \pm 6.53$ & $\hl{\textbf{355.54}} \pm 10.76$ \\
\texttt{pole}            & $183.21 \pm 41.49$ & $564.71 \pm 160.00$ & $\underline{871.69} \pm 105.16$ & $281.23 \pm 120.12$ & $773.35 \pm 143.52$ & $\hl{\textbf{905.68}} \pm 67.33$ \\
\texttt{run}             & $55.38 \pm 11.46$ & $192.43 \pm 53.47$ & $803.42 \pm 89.84$ & $509.15 \pm 155.38$ & $\underline{830.52} \pm 53.43$ & $\hl{\textbf{878.04}} \pm 38.31$ \\
\texttt{sit\_hard}       & $468.54 \pm 296.99$ & $477.04 \pm 155.72$ & $\underline{722.33} \pm 187.68$ & $626.20 \pm 247.71$ & $705.07 \pm 255.65$ & $\hl{\textbf{863.70}} \pm 55.37$ \\
\texttt{sit\_simple}     & $639.18 \pm 219.99$ & $662.49 \pm 165.69$ & $905.84 \pm 58.29$ & $616.86 \pm 335.66$ & $\hl{\textbf{930.36}} \pm 14.62$ & $\underline{926.68} \pm 32.22$ \\
\texttt{slide}           & $126.93 \pm 13.00$ & $415.15 \pm 101.01$ & $807.12 \pm 135.16$ & $314.38 \pm 63.24$ & $\hl{\textbf{906.72}} \pm 47.50$ & $\underline{867.49} \pm 36.29$ \\
\texttt{stair}           & $63.72 \pm 5.98$ & $\underline{295.60} \pm 116.40$ & $269.26 \pm 62.16$ & $69.50 \pm 25.87$ & $277.22 \pm 77.26$ & $\hl{\textbf{593.26}} \pm 93.74$ \\
\texttt{stand}           & $696.81 \pm 161.52$ & $721.35 \pm 150.11$ & $919.88 \pm 76.12$ & $912.65 \pm 67.68$ & $\underline{921.45} \pm 60.62$ & $\hl{\textbf{921.75}} \pm 62.32$ \\
\texttt{walk}            & $604.75 \pm 282.99$ & $628.34 \pm 158.96$ & $893.02 \pm 86.72$ & $838.12 \pm 99.57$ & $\hl{\textbf{942.96}} \pm 3.13$ & $\underline{923.64} \pm 32.24$ \\
\midrule
Avg Improvement & Baseline & $+281.3\%$ & $\underline{+421.9\%}$ & $+172.3\%$ & $+377.7\%$ & $\hl{\textbf{+581.3\%}}$ \\
\bottomrule
\end{tabular}%
}
% \vskip -0.2in
\end{table}

\begin{figure}[t!]
    \centering
    \includegraphics[width=1.0\linewidth]{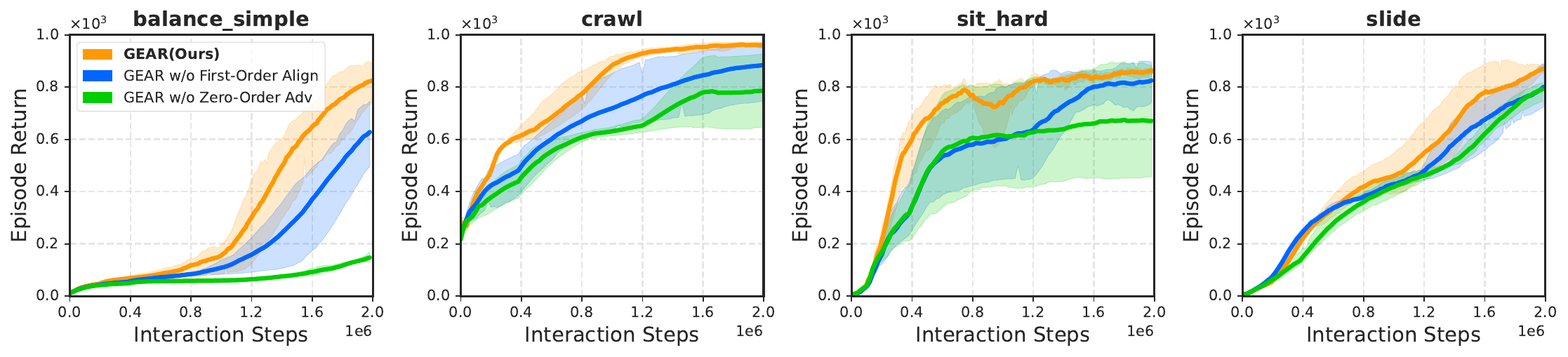}
    \vskip -0.05in
    \caption{\textbf{Component ablation of GEAR on 4 HumanoidBench H1hand tasks.} We compare full GEAR with variants that remove first-order gradient alignment or zero-order advantage modulation while keeping all other training settings unchanged.}
    \label{fig:ablation_study}
    
\end{figure}

\subsection{Experimental Results}
\paragraph{Results on HumanoidBench.}
All training curves and detailed numerical results are presented in Figure \ref{fig:humanoid_bench} and Table \ref{tab:final_performance}. GEAR achieves the highest final returns in \textbf{8} out of 11 high-dimensional \texttt{HumanoidBench} locomotion tasks and yielding a striking \textbf{+581.3\%} average improvement over the base TD-MPC2 algorithm. While these tasks pose significant challenges due to their massive state-action spaces and complex whole-body dynamics, GEAR demonstrates remarkable stability and effectiveness. This substantial margin over the unaligned baseline underscores the necessity of effectively bridging the planner-actor mismatch.

Compared to two representative baselines, BOOM and TD-M(PC)$^2$, GEAR achieves faster convergence and superior asymptotic performance. These methods exemplify the typical extremes of policy extraction: BOOM's \textit{Forward KL} offers likelihood-free stability but suffers from mode-covering conflicts and weight explosions, whereas the \textit{Reverse KL} in TD-M(PC)$^2$ provides mode-seeking guidance but relies on brittle proxy distributions that destabilize training. GEAR resolves this dilemma through a structurally unified, value-modulated extraction. By anchoring a likelihood-free objective with absolute, first-order geometric gating, GEAR eliminates Forward KL's mode conflicts and bypasses brittle proxies, driving focused and stable mode-seeking improvement. While baselines like BMPC and Vanilla MRS.Q show occasional successes, structural flaws cripple their overall performance. BMPC degrades into value-blind imitation, and Vanilla MRS.Q's massive Q-ensemble triggers crippling pessimism. In summary, by structurally embedding first-order value modulation, GEAR avoids these extremes and maintains clear, consistent advantages across all tasks.

\paragraph{Ablation Study.} We evaluate the contributions of zero-order advantage modulation $A^{(0)}$ and first-order gradient alignment $A^{(1)}$ on four HumanoidBench H1hand tasks. We compare full GEAR with two variants: \textit{GEAR w/o First-Order Align}, which relies only on the zero-order value comparison, and \textit{GEAR w/o Zero-Order Adv}, which removes zero-order advantage modulation. All other training settings are kept unchanged.

As shown in Figure~\ref{fig:ablation_study}, full GEAR achieves the highest final return across all four tasks and generally learns faster than the two ablated variants. Removing first-order alignment noticeably slows learning on \texttt{balance\_simple}, \texttt{crawl}, and \texttt{sit\_hard}, although the degradation is smaller on \texttt{slide}. This indicates that the local gradient information provides useful directional refinement beyond the zero-order value comparison.

Removing zero-order advantage modulation causes a more pronounced degradation. It makes little progress on \texttt{balance\_simple} and converges to lower performance on \texttt{crawl} and \texttt{sit\_hard}. On \texttt{slide}, it eventually approaches the other variants but remains less sample-efficient than full GEAR during the later stage of training. These results suggest that the zero-order term provides the primary value-based screening of candidate actions, while the first-order term further refines their extraction. Combining both signals therefore yields the most consistent learning performance across tasks.

\paragraph{Sensitivity to the Alignment Weight}
\begin{wrapfigure}[14]{r}{0.50\textwidth}
    \vspace{-0.8em}
    \centering
    \includegraphics[width=\linewidth]{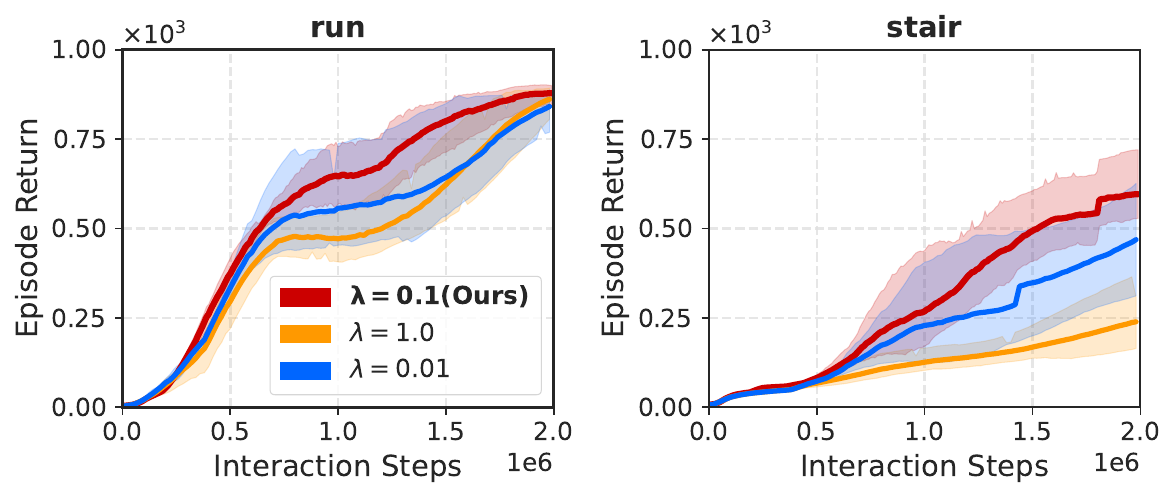}
    \vskip -0.1in
    \caption{\textbf{Sensitivity to the first-order alignment weight.} We vary $\lambda_{\mathrm{align}}\in\{0.01,0.1,1.0\}$ on \texttt{h1hand-run} and \texttt{h1hand-stair}, while fixing the zero-order scale to $1.0$ and keeping all other settings unchanged.}
    \label{fig:lambda_sensitivity}
\end{wrapfigure}

The coefficient $\lambda_{\mathrm{align}}$ controls the relative influence of the first-order directional correction with respect to the zero-order value comparison. To examine this trade-off, we vary $\lambda_{\mathrm{align}}\in\{0.01,0.1,1.0\}$ on \texttt{run} and \texttt{stair}. 

As shown in Figure~\ref{fig:lambda_sensitivity}, the intermediate value $\lambda_{\mathrm{align}}=0.1$ provides the strongest overall behavior. On \texttt{run}, all three settings eventually reach relatively high returns, but $\lambda_{\mathrm{align}}=0.1$ improves more rapidly during the middle stage of training and maintains a slight advantage at convergence. The difference is more pronounced on \texttt{stair}, where $\lambda_{\mathrm{align}}=0.1$ learns faster and reaches a substantially higher final return than the other settings.

With $\lambda_{\mathrm{align}}=0.01$, the first-order signal is weak, so policy extraction relies mainly on zero-order value comparison and benefits less from directional refinement. In contrast, $\lambda_{\mathrm{align}}=1.0$ overemphasizes local critic gradients, increasing sensitivity to gradient variation and slowing learning, particularly on \texttt{stair}. The intermediate value $0.1$ retains the zero-order term as the primary screening criterion while preserving a meaningful first-order correction.

Although these two tasks do not establish a universally optimal coefficient, the results suggest that $\lambda_{\mathrm{align}}=0.1$ balances learning efficiency and final performance. We use it as the default, while task-specific tuning may yield further improvements.

\section{Conclusion}
In this paper, we presented GEAR, a gradient-aligned policy extraction algorithm that effectively resolves the planner-actor mismatch in hybrid MBRL. By structurally integrating first-order Q-gradients with an absolute geometric gating mechanism, GEAR successfully eliminates the mode-covering objective conflicts inherent in standard forward KL approaches. Extensive empirical evaluations on the highly challenging \texttt{HumanoidBench} suite demonstrate that GEAR achieves SOTA performance, thoroughly outperforming existing baselines in both asymptotic returns and stability.

\paragraph{Limitation and Future Work.} GEAR's reliance on first-order Q-gradients assumes a locally linear value landscape, limiting performance in highly non-convex environments. Future work could extend this alignment via a second-order Taylor expansion of the HJB equation. By incorporating the Hessian for curvature-aware modulation, the algorithm could better distinguish local maxima from saddle points, ensuring robust policy extraction in complex continuous control.

\section*{Acknowledgements}
The authors would like to thank the anonymous reviewers for their valuable feedback. This work was partially supported by the National Key Research and Development Program of China (Grant No. 2025YFC3309100),  the National Natural Science Foundation of China (Grant No. 62276024), the Beijing Natural Science Foundation (Grant No. 4262066), and the Fundamental Research Funds for the Central Universities (Grant No. 2025CX01010). This work was also supported by the Intelligent Computing Platform of Beijing Institute of Technology (BIT).

\clearpage

\bibliographystyle{unsrt}
\bibliography{ref}

%%%%%%%%%%%%%%%%%%%%%%%%%%%%%%%%%%%%%%%%%%%%%%%%%%%%%%%%%%%%
\clearpage

\appendix

\section{Proof}
\subsection{Derivation of the Extraction Objective Equivalence}
\label{appendix:objective_derivation}

In Section 4.1, we define the implicit refined target distribution $\tilde{\Pi}$ as:
\begin{equation}
    \tilde{\Pi}(\mathbf{a}|\mathbf{z}) = \frac{1}{Z(\mathbf{z})} w_{\text{align}}(\mathbf{z}, \mathbf{a}) \Pi(\mathbf{a}|\mathbf{z}),
\end{equation}
where $Z(\mathbf{z}) = \int w_{\text{align}}(\mathbf{z}, \mathbf{a}) \Pi(\mathbf{a}|\mathbf{z}) d\mathbf{a} \equiv \mathbb{E}_{\mathbf{a} \sim \Pi} [w_{\text{align}}(\mathbf{z}, \mathbf{a})]$ is the state-dependent partition function ensuring that $\tilde{\Pi}$ is a valid probability distribution.

Our goal is to optimize the actor parameters $\theta$ by minimizing the forward KL divergence from this target distribution to the parametric policy $\pi_\theta$:
\begin{equation}
\begin{aligned}
    \arg\min_\theta \mathcal{D}_{\mathrm{KL}}(\tilde{\Pi} \parallel \pi_\theta) 
    &= \arg\min_\theta \int \tilde{\Pi}(\mathbf{a}|\mathbf{z}) \log \frac{\tilde{\Pi}(\mathbf{a}|\mathbf{z})}{\pi_\theta(\mathbf{a}|\mathbf{z})} d\mathbf{a} \\
    &= \arg\min_\theta \left( \mathbb{E}_{\mathbf{a} \sim \tilde{\Pi}} [\log \tilde{\Pi}(\mathbf{a}|\mathbf{z})] - \mathbb{E}_{\mathbf{a} \sim \tilde{\Pi}} [\log \pi_\theta(\mathbf{a}|\mathbf{z})] \right).
\end{aligned}
\end{equation}
Since the first term (the entropy of $\tilde{\Pi}$) is strictly independent of the actor parameters $\theta$, minimizing the KL divergence is mathematically equivalent to maximizing the second term (the cross-entropy):
\begin{equation}
    \arg\min_\theta \mathcal{D}_{\mathrm{KL}}(\tilde{\Pi} \parallel \pi_\theta) = \arg\max_\theta \mathbb{E}_{\mathbf{a} \sim \tilde{\Pi}} [\log \pi_\theta(\mathbf{a}|\mathbf{z})].
\end{equation}
By expanding the expectation over $\tilde{\Pi}$ using its definition, we can rewrite the objective in terms of the original planner distribution $\Pi$:
\begin{equation}
\begin{aligned}
    \arg\max_\theta \mathbb{E}_{\mathbf{a} \sim \tilde{\Pi}} [\log \pi_\theta(\mathbf{a}|\mathbf{z})] 
    &= \arg\max_\theta \int \left( \frac{1}{Z(\mathbf{z})} w_{\text{align}}(\mathbf{z}, \mathbf{a}) \Pi(\mathbf{a}|\mathbf{z}) \right) \log \pi_\theta(\mathbf{a}|\mathbf{z}) d\mathbf{a} \\
    &= \arg\max_\theta \frac{1}{Z(\mathbf{z})} \int \Pi(\mathbf{a}|\mathbf{z}) \Big( w_{\text{align}}(\mathbf{z}, \mathbf{a}) \log \pi_\theta(\mathbf{a}|\mathbf{z}) \Big) d\mathbf{a} \\
    &= \arg\max_\theta \frac{1}{Z(\mathbf{z})} \mathbb{E}_{\mathbf{a} \sim \Pi} \big[ w_{\text{align}}(\mathbf{z}, \mathbf{a}) \log \pi_\theta(\mathbf{a}|\mathbf{z}) \big].
\end{aligned}
\end{equation}
Finally, because the partition function $Z(\mathbf{z})$ depends only on the state $\mathbf{z}$ and the static buffer distribution $\Pi$, it acts as a strictly positive constant with respect to the optimization variables $\theta$. Scaling an objective function by a positive constant does not alter the location of its global or local optima. Therefore, we arrive at the exact unnormalized weighted likelihood objective used in our practical implementation:
\begin{equation}
    \arg\min_\theta \mathcal{D}_{\mathrm{KL}}(\tilde{\Pi} \parallel \pi_\theta) \equiv \arg\max_\theta \mathbb{E}_{\mathbf{a} \sim \Pi} \big[ w_{\text{align}}(\mathbf{z}, \mathbf{a}) \log \pi_\theta(\mathbf{a}|\mathbf{z}) \big].
\end{equation}
This concludes the derivation, proving that optimizing our computationally tractable in-sample objective strictly aligns the policy with the refined target distribution.

\subsection{Proof of Theorem \ref{prop:support_sparsity}: Breaking Mode-Covering}
\label{appendix:proof_support_sparsity}

In this section, we provide the formal proof for Theorem \ref{prop:support_sparsity}, demonstrating how our truncated weighting mechanism structurally prevents mode-covering behavior by inducing support sparsity.

\begin{proof}
Let the support set of a probability distribution $P$ over the continuous action space $\mathcal{A}$ be defined as $\mathrm{supp}(P(\cdot|\mathbf{z})) = \{\mathbf{a} \in \mathcal{A} \mid P(\mathbf{a}|\mathbf{z}) > 0\}$. The objective of forward KL-based policy extraction is to minimize $\mathcal{D}_{\mathrm{KL}}(\tilde{\Pi} \parallel \pi_\theta)$, which contains the cross-entropy term $-\mathbb{E}_{\mathbf{a} \sim \tilde{\Pi}} [\log \pi_\theta(\mathbf{a}|\mathbf{z})]$. To avoid an infinite penalty (i.e., $\log \pi_\theta(\mathbf{a}|\mathbf{z}) \to -\infty$), the learned policy $\pi_\theta$ must satisfy $\mathrm{supp}(\pi_\theta) \supseteq \mathrm{supp}(\tilde{\Pi})$. 

\textbf{Step 1: Standard Exponential Weighting (Mode-Covering).}
In standard methods like BOOM, the refined target distribution is proportional to an exponentially weighted planner distribution:
\begin{equation}
    \tilde{\Pi}_{\text{exp}}(\mathbf{a}|\mathbf{z}) \propto \exp\left(\frac{Q(\mathbf{z}, \mathbf{a})}{\tau}\right) \Pi(\mathbf{a}|\mathbf{z}).
\end{equation}
Since the exponential function is strictly positive ($\exp(x) > 0$ for all $x \in \mathbb{R}$), the target distribution satisfies $\tilde{\Pi}_{\text{exp}}(\mathbf{a}|\mathbf{z}) > 0 \iff \Pi(\mathbf{a}|\mathbf{z}) > 0$. Therefore, the support set is strictly preserved:
\begin{equation}
    \mathrm{supp}(\tilde{\Pi}_{\text{exp}}) = \mathrm{supp}(\Pi).
\end{equation}
Consequently, the actor $\pi_\theta$ is forced to assign non-zero probability mass to \textit{every} action explored by the planner, including highly suboptimal ones, thereby strictly enforcing mode-covering.

\textbf{Step 2: Our Truncated Weighting (Support Sparsity).}
In our formulation, the refined target distribution is defined as:
\begin{equation}
    \tilde{\Pi}_{\text{ours}}(\mathbf{a}|\mathbf{z}) \propto \left[ \mathrm{clip}\left(1 + \frac{A(\mathbf{z}, \mathbf{a})}{2}, 0, w_{\max}\right) \right]^2 \Pi(\mathbf{a}|\mathbf{z}).
\end{equation}
Due to the hard lower-bound truncation at zero, for any action $\mathbf{a}$ where the modulated advantage satisfies $A(\mathbf{z}, \mathbf{a}) \le -2$, the imitation weight evaluates to exactly $0$. Let this subset of suboptimal actions be denoted as $\mathcal{A}_{\text{subopt}}(\mathbf{z}) = \{\mathbf{a} \in \mathrm{supp}(\Pi) \mid A(\mathbf{z}, \mathbf{a}) \le -2\}$.

For any action $\mathbf{a} \in \mathcal{A}_{\text{subopt}}(\mathbf{z})$, the probability mass in our target distribution becomes:
\begin{equation}
    \tilde{\Pi}_{\text{ours}}(\mathbf{a}|\mathbf{z}) \propto 0 \cdot \Pi(\mathbf{a}|\mathbf{z}) = 0.
\end{equation}
This mathematically removes the suboptimal region from the support set, yielding:
\begin{equation}
    \mathrm{supp}(\tilde{\Pi}_{\text{ours}}) = \mathrm{supp}(\Pi) \setminus \mathcal{A}_{\text{subopt}}(\mathbf{z}).
\end{equation}

\textbf{Conclusion.}
Because $\mathcal{A}_{\text{subopt}}(\mathbf{z})$ is excluded from $\mathrm{supp}(\tilde{\Pi}_{\text{ours}})$, the learned policy $\pi_\theta$ is no longer penalized for assigning zero probability to these inferior actions. This frees the actor to aggressively shrink its variance and concentrate its probability mass solely on the geometrically aligned, high-value regions $\mathrm{supp}(\tilde{\Pi}_{\text{ours}})$, thus successfully enabling in-sample mode-seeking behavior.
\end{proof}

\subsection{Proof of Theorem \ref{thm:gradient_ascent}: Monotonic Local Ascent}
\label{appendix:proof_gradient_ascent}

In this section, we formally prove Theorem \ref{thm:gradient_ascent}, demonstrating that the inclusion of the first-order alignment score $A^{(1)}(\mathbf{z}, \mathbf{a})$ mathematically guarantees a superior or equal local ascent in the value landscape compared to a purely zero-order baseline.

\begin{proof}
Assume the actor is parameterized as a Gaussian policy $\pi_\theta(\mathbf{a}|\mathbf{z}) = \mathcal{N}(\mu_\theta(\mathbf{z}), \Sigma)$. For simplicity of analysis, assume an isotropic covariance $\Sigma = \sigma^2 I$. The gradient of the weighted log-likelihood objective with respect to the mean $\mu_\theta$ is given by:
\begin{equation}
    \nabla_{\mu_\theta} \mathbb{E}_{\mathbf{a} \sim \Pi} [w(\mathbf{z}, \mathbf{a}) \log \pi_\theta(\mathbf{a}|\mathbf{z})] = \frac{1}{\sigma^2} \mathbb{E}_{\mathbf{a} \sim \Pi} [w(\mathbf{z}, \mathbf{a}) (\mathbf{a} - \mu_\theta(\mathbf{z}))].
\end{equation}
By defining the behavioral cloning displacement vector as $\mathbf{d}_{\text{BC}}(\mathbf{z}, \mathbf{a}) \triangleq \mathbf{a} - \mu_\theta(\mathbf{z})$, the expected policy update direction $\Delta \mu_w$ driven by a weighting function $w$ is directly proportional to this expected displacement:
\begin{equation}
    \Delta \mu_w \propto \mathbb{E}_{\mathbf{a} \sim \Pi} \big[ w(\mathbf{z}, \mathbf{a}) \mathbf{d}_{\text{BC}}(\mathbf{z}, \mathbf{a}) \big].
\end{equation}
Let $\mathbf{d}_Q = \nabla_{\mathbf{a}} Q_\theta(\mathbf{z}, \mathbf{a}) |_{\mathbf{a}=\mu_\theta}$ be the local steepest ascent direction of the critic. Assuming the Q-function is locally linear within the support of the aligned planner samples (a standard first-order approximation), we have $\nabla_{\mathbf{a}} Q_\theta(\mathbf{z}, \mathbf{a}) \approx \mathbf{d}_Q$. Projecting the expected update direction $\Delta \mu_w$ onto the value gradient $\mathbf{d}_Q$ yields the expected local ascent. Based on our definition of the alignment score $A^{(1)}(\mathbf{z}, \mathbf{a}) = \langle \mathbf{d}_{\text{BC}}, \mathbf{d}_Q \rangle$, we have:
\begin{equation}
    \mathbf{d}_Q^\top \Delta \mu_w \propto \mathbb{E}_{\mathbf{a} \sim \Pi} \big[ w(\mathbf{z}, \mathbf{a}) \mathbf{d}_Q^\top \mathbf{d}_{\text{BC}}(\mathbf{z}, \mathbf{a}) \big] = \mathbb{E}_{\mathbf{a} \sim \Pi} \big[ w(\mathbf{z}, \mathbf{a}) A^{(1)}(\mathbf{z}, \mathbf{a}) \big].
\end{equation}
Next, we define the final weighting functions for the baseline and our method. According to Eq.~\ref{eq:final_weight}, the imitation weight is computed via a truncated polynomial function $f(x) = [\mathrm{clip}(1 + x/2, 0, w_{\max})]^2$. Crucially, $f(x)$ is a \textit{monotonically non-decreasing} function for all $x \in \mathbb{R}$.

Let $w_{\text{zero}} = f(A^{(0)})$ be the weight driven by the baseline zero-order advantage, and $w_{\text{align}} = f(A^{(0)} + \lambda \cdot \mathbbm{1}_{A^{(0)}(\mathbf{z}, \mathbf{a}) > 0} \cdot A^{(1)})$ be our aligned weight. The difference in the projected local ascent between our method and the baseline is proportional to:
\begin{equation}
\begin{aligned}
    \mathbf{d}_Q^\top (\Delta \mu_{\text{align}} - \Delta \mu_{\text{zero}}) &= \mathbf{d}_Q^\top \Delta \mu_{\text{align}} - \mathbf{d}_Q^\top \Delta \mu_{\text{zero}} \\
    &\propto \mathbb{E}_{\mathbf{a} \sim \Pi} \big[ w_{\text{align}}(\mathbf{z}, \mathbf{a}) A^{(1)}(\mathbf{z}, \mathbf{a}) \big] - \mathbb{E}_{\mathbf{a} \sim \Pi} \big[ w_{\text{zero}}(\mathbf{z}, \mathbf{a}) A^{(1)}(\mathbf{z}, \mathbf{a}) \big] \\
    &= \mathbb{E}_{\mathbf{a} \sim \Pi} \Big[ \big(w_{\text{align}}(\mathbf{z}, \mathbf{a}) - w_{\text{zero}}(\mathbf{z}, \mathbf{a})\big) A^{(1)}(\mathbf{z}, \mathbf{a}) \Big].
\end{aligned}
\end{equation}
We now analyze the term inside the expectation, denoted as $\Psi = (w_{\text{align}} - w_{\text{zero}}) A^{(1)}(\mathbf{z}, \mathbf{a})$, evaluating it across all possible conditions:
\begin{itemize}
    \item \textbf{Case 1 ($A^{(0)} \le 0$):} The indicator function evaluates to $0$. Thus, the inputs to the weight function are identical ($w_{\text{align}} = w_{\text{zero}}$), yielding $\Psi = 0$.
    \item \textbf{Case 2 ($A^{(0)} > 0$ and $A^{(1)} > 0$):} The positive alignment score increases the input to the weight function. Due to the monotonically non-decreasing nature of $f(x)$, we have $w_{\text{align}} \ge w_{\text{zero}}$, which means $(w_{\text{align}} - w_{\text{zero}}) \ge 0$. Multiplying by $A^{(1)} > 0$ strictly yields $\Psi \ge 0$.
    \item \textbf{Case 3 ($A^{(0)} > 0$ and $A^{(1)} < 0$):} The negative alignment score decreases the input to the weight function. Due to monotonicity, $w_{\text{align}} \le w_{\text{zero}}$, resulting in $(w_{\text{align}} - w_{\text{zero}}) \le 0$. Since $A^{(1)} < 0$, the product of two non-positive terms yields $\Psi \ge 0$.
\end{itemize}

Since $\Psi \ge 0$ holds universally for all possible sampled actions, its mathematical expectation must be non-negative:
\begin{equation}
    \mathbb{E}_{\mathbf{a} \sim \Pi} \Big[ \big(w_{\text{align}} - w_{\text{zero}}\big) A^{(1)}(\mathbf{z}, \mathbf{a}) \Big] \ge 0.
\end{equation}
This concludes the proof, formally establishing that $\mathbf{d}_Q^\top \Delta \mu_{\text{align}} \ge \mathbf{d}_Q^\top \Delta \mu_{\text{zero}}$. By modulating the empirical actions based on directional consistency, our method mathematically acts as a positive drift, ensuring the policy update takes a steeper path in the value landscape compared to blind zero-order imitation.
\end{proof}

\clearpage

\section{Implementation Details}
\label{sec:imple_details}
We compare GEAR against representative online RL algorithms, with a specific focus on planning-driven MBRL and recent policy extraction methods. To ensure a fair comparison, we utilize the official implementations and default hyperparameter settings for most baselines unless otherwise specified.

\subsection{Hyperparameters}
\begin{table}[htbp]
\centering
\caption{\textbf{Hyperparameter settings.} \hl{New or changed} hyperparameters are highlighted}
\label{tab:hyperparameters}
\begin{tabular}{cll}
\toprule
& \textbf{Hyperparameter} & \textbf{Value} \\
\midrule
\cellcolor{softblue} GEAR(Ours) &  \cellcolor{softblue} Scaling temperature & \cellcolor{softblue} 1 \\
\cellcolor{softblue} & \cellcolor{softblue} Alignment strength ($\lambda$) & \cellcolor{softblue} 0.1 \\
\midrule
& Learning rate & $3 \times 10^{-4}$ \\
& Target network update rate & 0.5 \\
& Encoder learning rate & $1 \times 10^{-4}$ \\
& Discount factor ($\gamma$) & 0.99 \\
& Action repeat & 1 \\
Training & Gradient Clipping Norm & 20 \\
& Replay batch size & 256 \\
& Optimizer & Adam \\
& Buffer size & 1,000,000 \\
& Loss norm & Moving (5\%, 95\%) \\
& Interaction Steps & 2,000,000 \\
& Sampling & Uniform \\
\midrule
& Reward loss coefficient ($c_r$) & 0.1 \\
& Dynamics loss coefficient ($c_f$) & 20 \\
World Model & Value loss coefficient ($c_q$) & 0.1 \\
& Value functions ensemble & 5 \\
& Number of value bins & 101 \\
& Warmup steps & 5000 \\
\midrule
& MPPI Iterations & 6 (8 if $\|\mathcal{A}\| > 20$) \\
& Minimum planner std & 0.05 \\
& Population size & 512 \\
Planner & Maximum planner std & 2 \\
& Number of elites & 64 \\
& Horizon & 3 \\
& Policy prior samples & 24 \\
\midrule
& Minimum policy log std & Defaule: -10 \\
&&\cellcolor{softblue}BMPC: -3\\
Actor & Entropy coefficient & $1 \times 10^{-4}$ \\
& Maximum policy log std & Default: 2 \\
&&\cellcolor{softblue}BMPC: 1\\
\midrule
& Q-ensemble size & Default: 5 \\
&&\cellcolor{softblue}Vanilla MRS.Q: 10 \\
& Encoder layers & 2 \\
& Latent space dimension & 512 \\
& Encoder dimension & 256 \\
Architecture (5M) & Task embedding dimension & 96 \\
& MLP hidden layer dimension & 512 \\
& Q function drop out rate & 0.01 \\
& MLP activation & Mish \\
& MLP Normalization & LayerNorm \\
\bottomrule
\end{tabular}
\end{table}

\subsection{Algorithm}
\vspace{-5pt}
\begin{algorithm}[h!]
\caption{GEAR: Gradient-Aligned Policy Extraction}
\label{alg:gear_compact}
\begin{algorithmic}[1]
\Require Replay buffer $\mathcal{D}$, hyperparameters $\alpha, \lambda, w_{\max}$
\State Initialize policy $\pi_\theta$, value $Q_\theta$, world model $\mathcal{M}$
\Statex \textcolor{blue!80}{$\triangleright$ Gradient-aligned policy extraction}
\Procedure{GEAR-Update}{$\pi_\theta, Q_\theta, \mathcal{D}$}
    \State Sample planner transitions $(s, a) \sim \mathcal{D}$
    \State Compute zero-order global advantage $A^{(0)}(z, a)$ by Eq.~\ref{eq:zero_adv}
    \State Compute first-order local alignment $A^{(1)}(z, a)$ by Eq.~\ref{eq:first_adv}
    \State Modulate advantage $A(z, a) \leftarrow A^{(0)}(z, a) + \lambda \cdot \mathbbm{1}_{A^{(0)}>0} \cdot A^{(1)}(z, a)$
    \State Compute gradient-aligned weights $w_{\text{align}}(z, a)$ by Eq.~\ref{eq:final_weight}
    \State Update $\pi_\theta$ by maximizing unified objective $\mathcal{J}_{\text{align}}(\theta)$ in Eq.~\ref{eq:extraction_objective}
\EndProcedure
\Statex \textcolor{blue!80}{$\triangleright$ Hybrid MBRL training loop}
\For{iteration $t = 1, 2, \cdots, N$}
    \State Plan $a \sim \mathcal{P}(\pi_\theta, \mathcal{M})$, interact, and append to $\mathcal{D}$
    \State Update world model $\mathcal{M}$ and value $Q_\theta$ using $\mathcal{D}$
    \State \Call{GEAR-Update}{$\pi_\theta, Q_\theta, \mathcal{D}$}
\EndFor
\end{algorithmic}
\end{algorithm}
\vspace{-10pt}

\subsection{Baselines}
\paragraph{TD-MPC2 \cite{tdmpc2}.} A foundational planning-driven MBRL algorithm that relies on an MPPI planner without explicit actor-planner alignment. We obtain its results of 3 seeds from the official codebase\footnote{\url{https://github.com/carlosferrazza/humanoid-bench}}.

\paragraph{BMPC \cite{bmpc}.} An actor-aligned variant of TD-MPC2 that distills the online MPPI planner via behavioral cloning, which heavily relies on frequent online re-planning. We reproduce its performance using the author-provided official implementation\footnote{\url{https://github.com/wertyuilife2/bmpc}}.

\paragraph{BOOM \cite{boom}.} An extraction method that incorporates a likelihood-free forward KL penalty for in-sample imitation, representing inherently mode-covering extraction. We evaluate it using the default configurations from its official repository\footnote{\url{https://github.com/molumitu/BOOM_MBRL}}.

\paragraph{TD-M(PC)$^2$ \cite{tdmpc_square}.} An approach adopting a reverse KL regularizer, which forces reliance on an approximate parametric proxy. Results are obtained by running the official source code\footnote{\url{https://github.com/DarthUtopian/tdmpc_square_public}} under standard settings.

\paragraph{Vanilla MRS.Q \cite{mrsq}.} For fair comparison, we reimplement its core mechanism within the TD-MPC2 architecture. Specifically, we suppress OOD overestimation via aggressive minimization across a massive Q-ensemble, matching the original paper's intent.

\clearpage

\subsection{Computational Resources and Efficiency}
\label{app:computational_resources}

All experiments were conducted on a server equipped with two Intel Xeon Gold 6240 CPUs (72 threads) and ten NVIDIA GeForce RTX 2080 Ti GPUs. Each individual training run used a single GPU; multiple GPUs were used only to run independent tasks and random seeds in parallel.

To quantify computational efficiency, we measure the number of learnable parameters, end-to-end wall-clock training time, and throughput under a common budget of $2$M environment interaction steps. We additionally report the average performance improvement over TD-MPC2 to contextualize the performance--computation trade-off.

As shown in Table~\ref{tab:computational_efficiency}, GEAR contains $5.2$M learnable parameters, identical to TD-MPC2, BOOM, and TD-M(PC)$^2$, since it introduces no additional policy, critic ensemble, or world-model component. However, computing the action-space Q-gradient during actor training incurs additional runtime. GEAR requires $50.0$ hours at $11.0$ FPS, compared with $38.6$ hours at $14.4$ FPS for TD-MPC2 and $46.7$ hours at $11.9$ FPS for BOOM. Thus, GEAR introduces a $29.5\%$ wall-clock overhead relative to TD-MPC2 and a $7.1\%$ overhead relative to BOOM, while remaining $15.0\%$ faster than the online-replanning-based BMPC.

Despite this training-time overhead, GEAR achieves the largest average performance improvement in the comparison without increasing model size. These measurements characterize GEAR as providing a favorable performance--computation trade-off, rather than being universally the least expensive method. The additional computation is incurred only during actor training and introduces no additional test-time module.

\begin{table*}[h!]
\centering
\caption{\textbf{Computational efficiency under a common training budget of $2$M environment interaction steps.} Throughput denotes environment interaction steps per second, and Avg.\ Improvement is measured relative to TD-MPC2. }
\label{tab:computational_efficiency}
\small
\setlength{\tabcolsep}{6pt}
\renewcommand{\arraystretch}{1.1}
\begin{tabular}{lcccc}
\toprule
\textbf{Method}
& \textbf{Params.} $\downarrow$
& \textbf{Wall-clock Time (h)} $\downarrow$
& \textbf{Throughput (FPS)} $\uparrow$
& \makecell{\textbf{Avg.\ Improvement}\\
\textbf{vs.\ TD-MPC2 (\%)}} $\uparrow$ \\
\midrule
TD-MPC2
& $5.2$M
& $\mathbf{38.6}$
& $\mathbf{14.4}$
& -- \\

BMPC
& $\mathbf{3.4}$M
& $58.8$
& $9.4$
& $+281.3$ \\

BOOM
& $5.2$M
& $46.7$
& $11.9$
& $+421.9$ \\

TD-M(PC)$^2$
& $5.2$M
& $44.2$
& $12.6$
& $+377.7$ \\

Vanilla MRS.Q
& $8.3$M
& $45.6$
& $12.2$
& $+172.3$ \\

\textbf{GEAR (Ours)}
& $5.2$M
& $50.0$
& $11.0$
& $\mathbf{+581.3}$ \\
\bottomrule
\end{tabular}
\end{table*}

\clearpage

\section{Additional Experimental Results}

\subsection{Evolution of Imitation Weights}
To empirically validate how our HJB-derived geometric alignment effectively isolates mode-seeking targets, we track the distribution of imitation weights assigned to buffer samples throughout the training process. We categorize the samples into three distinct types based on our proposed metric:

\begin{itemize}
    \item \textbf{0-Order Reject (Grey)}: Suboptimal samples that are worse than the current actor's execution ($A^{(0)} \le 0$).
    \item \textbf{1st-Order Conflicting (Orange)}: Promising samples ($A^{(0)} > 0$) that conflict with the local Q-gradient direction.
    \item \textbf{1st-Order Aligned (Blue)}: High-quality samples that are both globally superior and geometrically aligned with the Q-gradient.
\end{itemize}
Figure \ref{fig:weight_vis} visualizes the weight distribution of BOOM (using relative batch-level Softmax) versus GEAR (using absolute truncated polynomial) over 1M training steps. This comparison clearly highlights two critical findings:

\begin{figure}[t!]
    \centering
    \includegraphics[width=1.0\linewidth]{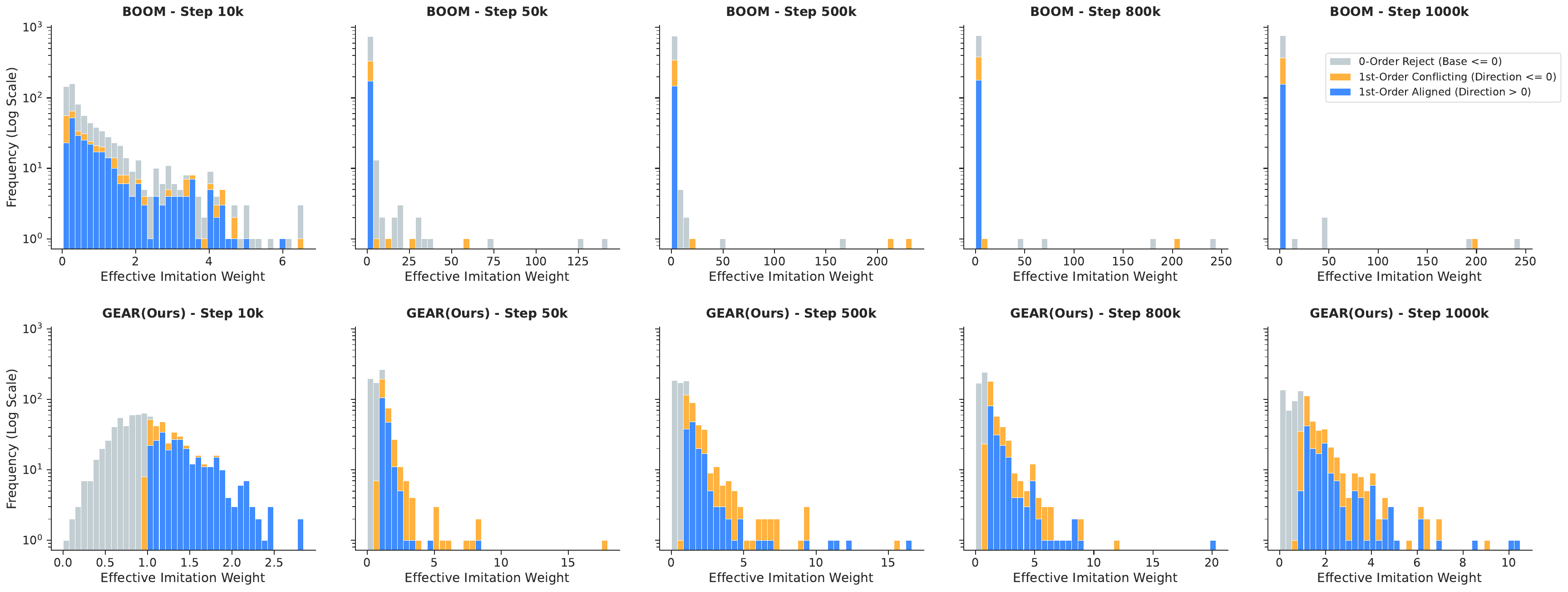}
    \vskip -0,1in
    \caption{\textbf{Visualization of imitation weight distributions in \texttt{pole} task.} The top row illustrates BOOM, which computes relative weights via a batch-level Softmax over Q-values. This relative mechanism inevitably forces a highly skewed weight concentration (note the massive x-axis scale). The bottom row shows GEAR, which computes absolute weights using zero-order gating and first-order alignment independent of the batch context. Colors denote our geometric categorization. Notably, GEAR successfully suppresses suboptimal targets (Grey) while maintaining a stable, bounded distribution of aligned samples (Blue).}
    \label{fig:weight_vis}
\end{figure}

\paragraph{Severe Instability and Extreme Weight Concentration in BOOM.}
The top row exposes the extreme numerical instability induced by BOOM's relative weighting mechanism. As training progresses from 10k to 1M steps, BOOM's weight distribution collapses into extreme sparsity, leading to a highly skewed weight allocation. The vast majority of samples are heavily diminished to near zero, while a minuscule fraction of samples absorbs the majority of the weight mass, resulting in massive weight explosions (note the BOOM x-axis scaling up to 250). In contrast, GEAR (bottom row) maintains a healthy, dense, and strictly bounded weight distribution throughout the entire training phase. By utilizing absolute polynomial truncation, GEAR ensures that the imitation weights are consistently constrained within a stable range ($[0, 20]$), completely avoiding the gradient explosions that plague relative Softmax assignments.

\paragraph{Absolute Gating Eradicates Spurious Imitation.}
Beyond numerical stability, BOOM’s high-weight composition exposes a fatal flaw in sample efficiency. Because BOOM evaluates samples relative to the mini-batch, it frequently assigns absurdly high weights to the suboptimal Grey samples, simply because they happen to be the ``least bad'' options in a poor batch. This forces the actor to blindly imitate globally inferior actions. Conversely, GEAR resolves this issue. Due to our absolute zero-order gating, the Grey samples are rigorously suppressed and clustered strictly near zero. The higher end of GEAR's imitation spectrum is populated by valid, geometrically aligned targets (Blue samples), ensuring that the policy is only updated toward superior behaviors.

In conclusion, the weight visualizations confirm that naive relative weighting inherently leads to unstable, sparse, and heavily flawed gradient assignments. By structurally integrating absolute gating and geometric alignment, GEAR ensures a stable, dense, and high-quality imitation process.

\subsection{Comparison with Classic RL Baselines}
\label{subsec:classic_rl_comparison}

To further contextualize the performance of GEAR, we benchmark it against two representative classic reinforcement learning paradigms: \textbf{DreamerV3} (a SOTA MBRL algorithm) and \textbf{SAC} (a standard model-free baseline). 

\begin{figure}[h!]
    \centering
    \includegraphics[width=1.0\linewidth]{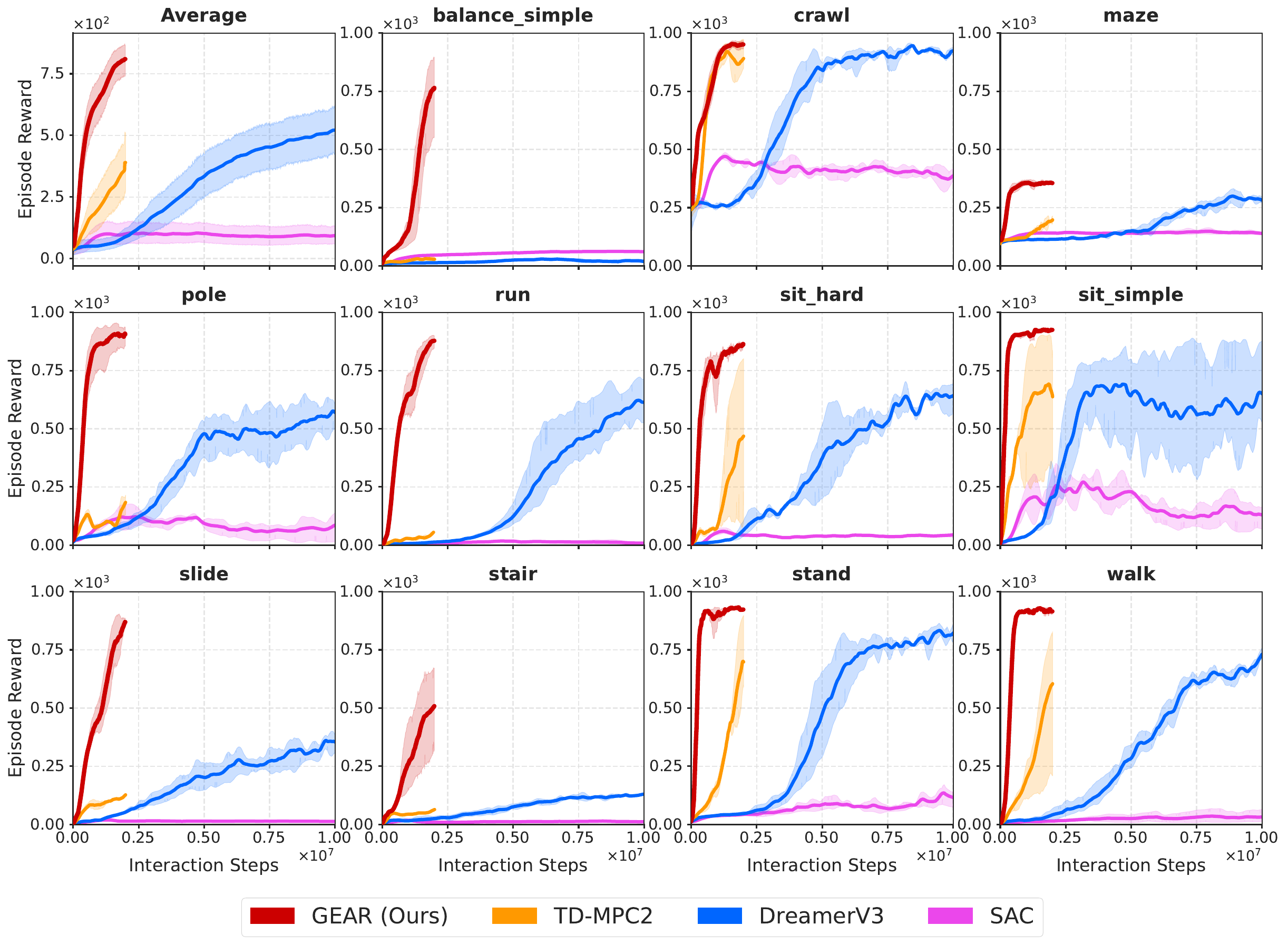}
    \vskip -0.1in
    \caption{\textbf{Comparison with classic RL baselines.} Training curves of our method alongside DreamerV3 and SAC. The experimental results for DreamerV3 and SAC are directly sourced from the official benchmark repository: \href{https://github.com/carlosferrazza/humanoid-bench}{\textcolor{blue}{\nolinkurl{https://github.com/carlosferrazza/humanoid-bench}}}.}
    \label{fig:dreamer}
\end{figure}

Crucially, as depicted by the x-axis in Figure.~\ref{fig:dreamer}, both DreamerV3 \cite{dreamerv3} and SAC \cite{sac} are trained for a full $10\text{M}$ environment interaction steps. In stark contrast, GEAR achieves convergence much earlier, typically requiring fewer than $2\text{M}$ steps.

The results highlight a profound gap in sample efficiency and capability. As a model-free method, SAC struggles with the high dimensionality and complex contact dynamics of the \texttt{HumanoidBench} tasks, largely flatlining near zero returns on challenging environments like \texttt{run}, \texttt{sit\_hard}, and \texttt{stair}. While the model-based DreamerV3 eventually discovers competent behaviors on several tasks (e.g., \texttt{crawl}, \texttt{stand}, and \texttt{walk}) toward the end of its 10M-step training budget, its learning pace is exceedingly slow. GEAR not only matches or surpasses the final asymptotic performance of DreamerV3 on almost all tasks but does so using approximately \textbf{one-fifth} of the interaction steps.

\newpage
\section*{NeurIPS Paper Checklist}

\begin{enumerate}

\item {\bf Claims}
    \item[] Question: Do the main claims made in the abstract and introduction accurately reflect the paper's contributions and scope?
    \item[] Answer: \answerYes{} % Replace by \answerYes{}, \answerNo{}, or \answerNA{}.
    \item[] Justification: The abstract and introduction clearly outline our primary contributions, theoretical findings, and experimental results.

\item {\bf Limitations}
    \item[] Question: Does the paper discuss the limitations of the work performed by the authors?
    \item[] Answer: \answerYes{} % Replace by \answerYes{}, \answerNo{}, or \answerNA{}.
    \item[] Justification: See Conclusion.

\item {\bf Theory assumptions and proofs}
    \item[] Question: For each theoretical result, does the paper provide the full set of assumptions and a complete (and correct) proof?
    \item[] Answer: \answerYes{} % Replace by \answerYes{}, \answerNo{}, or \answerNA{}.
    \item[] Justification: See detailed proofs in Appendix.

    \item {\bf Experimental result reproducibility}
    \item[] Question: Does the paper fully disclose all the information needed to reproduce the main experimental results of the paper to the extent that it affects the main claims and/or conclusions of the paper (regardless of whether the code and data are provided or not)?
    \item[] Answer: \answerYes{} % Replace by \answerYes{}, \answerNo{}, or \answerNA{}.
    \item[] Justification: The implementation details are provided in Appendix and the code is linked anonymously in the Abstract.

\item {\bf Open access to data and code}
    \item[] Question: Does the paper provide open access to the data and code, with sufficient instructions to faithfully reproduce the main experimental results, as described in supplemental material?
    \item[] Answer: \answerYes{} % Replace by \answerYes{}, \answerNo{}, or \answerNA{}.
    \item[] Justification: The code is linked anonymously in the Abstract.

\item {\bf Experimental setting/details}
    \item[] Question: Does the paper specify all the training and test details (e.g., data splits, hyperparameters, how they were chosen, type of optimizer) necessary to understand the results?
    \item[] Answer: \answerYes{} % Replace by \answerYes{}, \answerNo{}, or \answerNA{}.
    \item[] Justification: See implementation details in Appendix.

\item {\bf Experiment statistical significance}
    \item[] Question: Does the paper report error bars suitably and correctly defined or other appropriate information about the statistical significance of the experiments?
    \item[] Answer: \answerYes{} % Replace by \answerYes{}, \answerNo{}, or \answerNA{}.
    \item[] Justification: The curves and shaded areas in our paper represent the mean and 95\% confidence intervals (CIs) over 5 independent runs.

\item {\bf Experiments compute resources}
    \item[] Question: For each experiment, does the paper provide sufficient information on the computer resources (type of compute workers, memory, time of execution) needed to reproduce the experiments?
    \item[] Answer: \answerYes{} % Replace by \answerYes{}, \answerNo{}, or \answerNA{}.
    \item[] Justification: See Section Computational Resources in Appendix.
    
\item {\bf Code of ethics}
    \item[] Question: Does the research conducted in the paper conform, in every respect, with the NeurIPS Code of Ethics \url{https://neurips.cc/public/EthicsGuidelines}?
    \item[] Answer: \answerYes{} % Replace by \answerYes{}, \answerNo{}, or \answerNA{}.
    \item[] Justification: We have reviewed the NeurIPS Code of Ethics and ensure that our paper complies with them.

\item {\bf Broader impacts}
    \item[] Question: Does the paper discuss both potential positive societal impacts and negative societal impacts of the work performed?
    \item[] Answer: \answerNA{} % Replace by \answerYes{}, \answerNo{}, or \answerNA{}.
    \item[] Justification: This paper focuses on fundamental algorithmic improvements to MBRL in simulated environments. As foundational research without a direct path to specific, deployable applications, it does not present immediate positive or negative societal impacts.
    
\item {\bf Safeguards}
    \item[] Question: Does the paper describe safeguards that have been put in place for responsible release of data or models that have a high risk for misuse (e.g., pre-trained language models, image generators, or scraped datasets)?
    \item[] Answer: \answerNA{} % Replace by \answerYes{}, \answerNo{}, or \answerNA{}.
    \item[] Justification: This paper poses no such risks.

\item {\bf Licenses for existing assets}
    \item[] Question: Are the creators or original owners of assets (e.g., code, data, models), used in the paper, properly credited and are the license and terms of use explicitly mentioned and properly respected?
    \item[] Answer: \answerYes{} % Replace by \answerYes{}, \answerNo{}, or \answerNA{}.
    \item[] Justification: We have cite the original paper that produced the code package or dataset correctly.

\item {\bf New assets}
    \item[] Question: Are new assets introduced in the paper well documented and is the documentation provided alongside the assets?
    \item[] Answer: \answerNA{} % Replace by \answerYes{}, \answerNo{}, or \answerNA{}.
    \item[] Justification: This paper does not release new assets.

\item {\bf Crowdsourcing and research with human subjects}
    \item[] Question: For crowdsourcing experiments and research with human subjects, does the paper include the full text of instructions given to participants and screenshots, if applicable, as well as details about compensation (if any)? 
    \item[] Answer: \answerNA{} % Replace by \answerYes{}, \answerNo{}, or \answerNA{}.
    \item[] Justification: This paper does not involve crowdsourcing nor research with human subjects.

\item {\bf Institutional review board (IRB) approvals or equivalent for research with human subjects}
    \item[] Question: Does the paper describe potential risks incurred by study participants, whether such risks were disclosed to the subjects, and whether Institutional Review Board (IRB) approvals (or an equivalent approval/review based on the requirements of your country or institution) were obtained?
    \item[] Answer: \answerNA{} % Replace by \answerYes{}, \answerNo{}, or \answerNA{}.
    \item[] Justification: This paper does not involve crowdsourcing nor research with human subjects.

\item {\bf Declaration of LLM usage}
    \item[] Question: Does the paper describe the usage of LLMs if it is an important, original, or non-standard component of the core methods in this research? Note that if the LLM is used only for writing, editing, or formatting purposes and does \emph{not} impact the core methodology, scientific rigor, or originality of the research, declaration is not required.
    %this research? 
    \item[] Answer: \answerNA{} % Replace by \answerYes{}, \answerNo{}, or \answerNA{}.
    \item[] Justification: The LLM is used only for editing and formatting.

\end{enumerate}

\end{document}